\documentclass[10pt,twocolumn,letterpaper]{article}

\makeatletter
\RequirePackage{times}
\RequirePackage{xspace}
\RequirePackage[dvipsnames]{xcolor}
\RequirePackage{graphicx}
\RequirePackage{amsmath}
\RequirePackage{amssymb}
\RequirePackage{booktabs}
\RequirePackage[numbers,sort&compress]{natbib}
\RequirePackage{silence}  %
\RequirePackage{etoolbox}

\RequirePackage[format=plain,labelformat=simple,labelsep=period,font=small,compatibility=false]{caption}
\RequirePackage[font=footnotesize,skip=3pt,subrefformat=parens]{subcaption}

\RequirePackage[hyphens]{url}
\font\elvbf  = ptmb scaled 1100
\font\tenbf  = ptmb scaled 1000

\providecommand{\@LN}[2]{}

\def\@maketitle{
   \newpage
   \null
   \vskip .375in
   \begin{center}
      {\Large \bf \@title \par}
      \vspace*{24pt}{
        \large
        \lineskip .5em
        \begin{tabular}[t]{c}
          \@author
        \end{tabular}
        \par
      }
      \vskip .5em
      \vspace*{12pt}
   \end{center}
}

\def\abstract{%
   \centerline{\large\bf Abstract}%
   \vspace*{12pt}\noindent%
   \it\ignorespaces%
}

\def\affiliation#1{\gdef\@affiliation{#1}} \gdef\@affiliation{}

\def\pp@section{\@startsection {section}{1}{\z@}
   {-14pt plus -3pt minus -2pt}{9pt} {\large\bf}}
\def\pp@ssect#1{\pp@section*{#1}}
\def\pp@sect#1{\pp@section{\texorpdfstring{\hskip -1em.~}{}#1}}
\def\section{\@ifstar\pp@ssect\pp@sect}

\def\pp@subsection{\@startsection {subsection}{2}{\z@}
   {-11pt plus -2pt minus -2pt}{7pt} {\elvbf}}
\def\pp@ssubsect#1{\pp@subsection*{#1}}
\def\pp@subsect#1{\pp@subsection{\texorpdfstring{\hskip -1em.~}{}#1}}
\def\subsection{\@ifstar\pp@ssubsect\pp@subsect}

\def\pp@subsubsection{\@startsection {subsubsection}{3}{\z@}
   {-9pt plus -2pt minus -2pt}{5pt} {\tenbf}}
\def\pp@ssubsubsect#1{\pp@subsubsection*{#1}}
\def\pp@subsubsect#1{\pp@subsubsection{\texorpdfstring{\hskip -1em.~}{}#1}}
\def\subsubsection{\@ifstar\pp@ssubsubsect\pp@subsubsect}

\DeclareRobustCommand\onedot{\futurelet\@let@token\@onedot}
\def\@onedot{\ifx\@let@token.\else.\null\fi\xspace}

\def\eg{\emph{e.g}\onedot}

\AtEndPreamble{
    \usepackage[capitalize]{cleveref}
    \crefname{section}{Sec.}{Secs.}
    \Crefname{section}{Section}{Sections}
    \Crefname{table}{Table}{Tables}
    \crefname{table}{Tab.}{Tabs.}
}

\RequirePackage[shortlabels,inline]{enumitem}
\setlist[itemize]{itemsep=3pt,leftmargin=*,topsep=4pt}
\setlist[enumerate]{itemsep=3pt,leftmargin=*,topsep=4pt}
\makeatother

\definecolor{dropN}{RGB}{165,165,165}
\definecolor{dropS}{RGB}{190,120,115}
\definecolor{dropM}{RGB}{215,60,50}
\definecolor{dropL}{RGB}{180,0,20}
\newcommand{\dN}[1]{\hspace{2pt}{\scriptsize\textcolor{dropN}{#1}}}
\newcommand{\dS}[1]{\hspace{2pt}{\scriptsize\textcolor{dropS}{#1}}}
\newcommand{\dM}[1]{\hspace{2pt}{\scriptsize\textcolor{dropM}{#1}}}
\newcommand{\dL}[1]{\hspace{2pt}{\scriptsize\textcolor{dropL}{\bfseries #1}}}

\usepackage{microtype}

\renewcommand{\paragraph}[1]{\par\vspace{.8em}\noindent\textbf{#1}\hspace{.5em}\ignorespaces}

\usepackage{placeins}


\definecolor{linkblue}{rgb}{0.21,0.49,0.74}
\usepackage[pagebackref,breaklinks,colorlinks,allcolors=linkblue]{hyperref}

\title{Motion Before Appearance: Synthetic Motion Pretraining for Multi-Frame Tiny Object Perception}

\author{
Youssef Beshir$^{1}$ \quad Youssef Korny$^{1}$ \quad Vithurshan Suthakar$^{1}$ \\
Regina S.K. Lee$^{1}$ \quad Shweta Mahajan$^{1,2}$ \quad Gunho Sohn$^{1,*}$ \\[2pt]
$^{1}$Lassonde School of Engineering, York University, Toronto, Canada \\
$^{2}$Vector Institute for AI, Toronto, Canada \\[2pt]
{\tt\small \{ybisher, ykorny, vithurs, reginal, shwemaha\}@yorku.ca} \\[1pt]
{\footnotesize $^*$Corresponding author: {\tt\small gsohn@yorku.ca}}
}

\begin{document}
\maketitle
\begin{abstract}
Tiny-object perception in video is limited by weak single-frame appearance and scarce temporal annotations. We introduce Motion Before Appearance (MBA), an architecture-agnostic pretraining principle and framework that teaches standard video backbones how tiny objects move before adapting to their appearance. An online generator produces grayscale clips in which moving targets and camera-locked distractors share one appearance distribution, making motion the discriminative cue; a disposable CenterNet-style head supervises localization and multi-lag association, and only the backbone weights transfer downstream. Applied to MViTv2-S and Slow-R50, continuing Kinetics-400 pretraining with MBA raises DUST detection AP by 8.00 points, MIST-Hard segmentation mIoU by 2.78 points, and ITSDT-15K detection mAP$_{50}$ by 2.57 points, and MBA outperforms supervised and self-supervised Kinetics-400 initializations in all but one architecture-matched comparison. Frozen-feature probes further show that MBA backbones encode velocity far more strongly than Kinetics-400 initializations, both under held-out synthetic shapes and backgrounds and on MIST benchmark data. Code and pretrained checkpoints will be made publicly available.
\end{abstract}
\space
\section{Introduction}
\label{sec:intro}

\begin{figure}[t]
  \centering
  \includegraphics[width=0.88\linewidth]{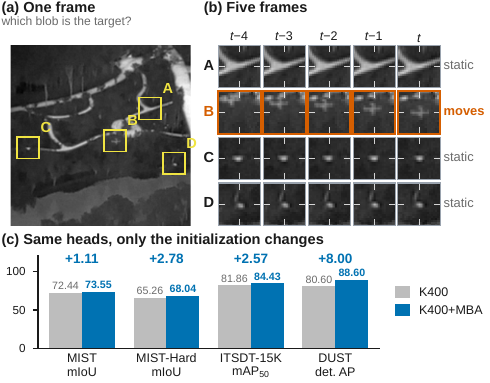}
  \caption{\textbf{Motion Before Appearance.}
  (a)~The newest frame of a MIST-Hard clip contains four few-pixel blobs (A--D); from appearance alone, none stands out as the target.
  (b)~The same patches over the five input frames, aligned to remove camera motion (white ticks: fixed patch center); clutter A, C and D stays in place (${\le}1.1$\,px), while the target B moves by 7\,px.
  (c)~MBA learns this cue from synthetic clips before adapting to target appearance (Fig.~\ref{fig:method}).
  With the backbone architecture and downstream heads unchanged, continuing pretraining of a Kinetics-400-initialized MViTv2-S with MBA improves segmentation on MIST and MIST-Hard and detection on ITSDT-15K and DUST.}
  \label{fig:teaser}
\end{figure}

Tiny-object perception is challenging because the visual evidence that conventional recognition relies on is often absent. Infrared targets and resident space objects (RSOs) may occupy only a few pixels with little texture, shape, or semantic structure~\cite{cheng2022towards,gao2026mist,suthakar2026onorbit}, and in infrared and long-range imagery these weak responses must be separated from structured clutter and sensor noise~\cite{dai2020asymmetric,li2021dense,wu2022uiunet,sun2025set}. Under low signal-to-clutter ratios or complex camera motion, a target can be nearly indistinguishable from a distractor in a single frame~\cite{gao2026mist,suthakar2026onorbit,jeong2025orbittrack}. Across frames, however, the ambiguity becomes tractable: scene-locked clutter follows the camera, whereas an independently moving target traces a coherent trajectory (Fig.~\ref{fig:teaser}a,b). For tiny objects, motion is therefore often the most reliable discriminative evidence, not merely supplementary context. This emphasis on motion echoes classical perception: point-light displays reveal structure through motion alone~\cite{johansson1973visual}, and infants group objects by common motion before shape or color~\cite{kellman1983perception,spelke1990principles}. It also underlies track-before-detect and shift-and-stack, which accumulate weak evidence along candidate trajectories before declaring a target~\cite{reed1983application,barniv1985dynamic,shao2014finding}.

Image backbones learn strong appearance representations from individual frames. Generic video backbones model time, but their architectures and pretraining objectives are developed for natural videos with large, textured actors rather than tiny objects with sparse spatial evidence~\cite{tran2017closer,bertasius2021spacetime,liu2021video,li2022uniformer,tong2022videomae}. Specialized multi-frame tiny-object networks address the right domain but typically learn temporal features jointly with a particular task head on limited labeled data~\cite{li2025directioncoded,xiao2023lstfenet,ying2025infrared,gao2026mist}, coupling motion learning to dataset-specific appearance and downstream supervision and limiting its reuse across sensors and tasks.

Our key observation is that target appearance changes across sensors, spectral bands, and environments, whereas relative motion cues---trajectory continuity and motion relative to the scene, independent of camera ego-motion---are more stable across these settings, although their image-space magnitude depends on frame rate, resolution, and viewpoint, which MBA therefore randomizes during pretraining. This suggests reversing the usual learning order: rather than first learning appearance and later asking a task head to recover motion, a tiny-object backbone should learn \emph{motion before appearance}. We call this principle \textbf{Motion Before Appearance (MBA)}.

\begin{figure*}[t]
  \centering
  \includegraphics[width=0.78\textwidth]{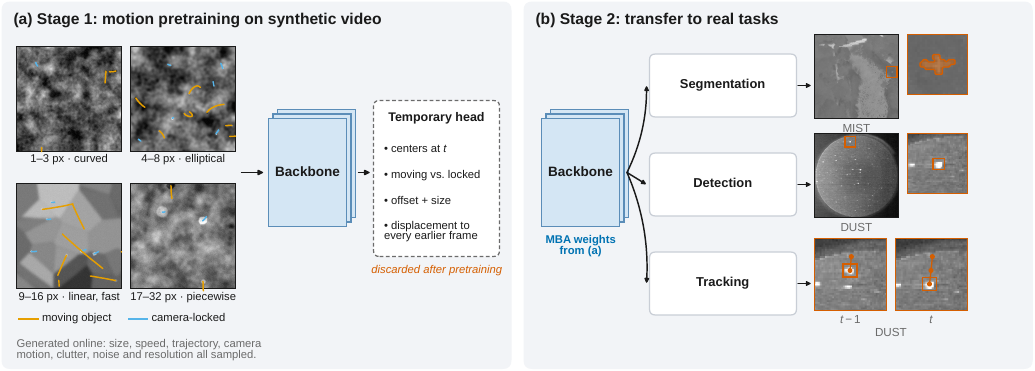}
  \caption{\textbf{Overview of MBA.}
  (a)~An online generator varies target size, speed, trajectory, camera motion, clutter, noise, and resolution (orange: independently moving objects; blue: camera-locked distractors). A standard video backbone (\eg, MViTv2-S or Slow-R50) processes 3--7 frames and sends reference-frame multi-scale features to a temporary head that predicts centers, motion class, offsets, sizes, and displacements to earlier frames; the head is then discarded.
  (b)~The resulting weights initialize the same backbone in existing MIST segmentation, ITSDT-15K detection, and DUST detection-and-tracking pipelines (MIST and DUST shown), with their heads and inference unchanged.}
  \label{fig:method}
\end{figure*}

MBA separates transferable motion learning from domain-specific appearance adaptation. Its online generator synthesizes grayscale clips spanning object scales, resolutions, trajectories, velocities, camera ego-motion, and clutter, in which moving targets and camera-locked distractors share one appearance distribution, so the backbone must distinguish them by temporal behavior. A temporary CenterNet-style head~\cite{zhou2019objects,zhou2020tracking} supervises localization and multi-lag association; after pretraining it is discarded, and only the backbone weights transfer to real data (Fig.~\ref{fig:method}).

MBA is a pretraining framework, not an architecture: it changes backbone initialization and leaves downstream decoders and heads unchanged. We apply it to two standard video backbones with different inductive biases, the multiscale transformer MViTv2-S~\cite{li2022mvitv2} and 3D-convolutional Slow-R50~\cite{feichtenhofer2019slowfast}, from random or Kinetics-400 weights~\cite{kay2017kinetics}, enabling controlled comparisons with supervised and self-supervised video pretraining~\cite{wei2022maskfeat,feichtenhofer2021largescale} under a fixed downstream head, losses, training recipe, and evaluation protocol.

We evaluate on three public benchmarks in which targets span a few pixels and single-frame appearance is unreliable: infrared segmentation on MIST~\cite{gao2026mist}, UAV infrared detection on ITSDT-15K~\cite{duan2024tripledomain}, and on-orbit RSO detection and tracking on DUST~\cite{suthakar2026onorbit}. In all but one architecture-matched comparison, MBA outperforms the tested supervised and self-supervised Kinetics-400 initializations, with larger gains where appearance is least reliable. Continuing Kinetics-400 pretraining with MBA (K400+MBA) raises DUST detection AP by 8.00 points and MOTA by 7.98 with the OrbitTrack head fixed~\cite{jeong2025orbittrack}, MIST-Hard mIoU by 2.78 (MViTv2-S) and 5.69 (Slow-R50), and ITSDT-15K mAP$_{50}$ by 2.57; on the easier MIST split, the MViTv2-S gain is 1.11. Frozen-feature probes further show that MBA yields stronger linear velocity decoding under the tested appearance shifts than the evaluated Kinetics-400 initializations.

\noindent Our contributions are threefold:
\begin{itemize}
    \item \textbf{Principle.} Building on the classic observation that motion reveals objects, from Gestalt common fate~\cite{wertheimer1923laws} to structure from motion~\cite{ullman1979interpretation}, MBA turns it into a pretraining principle: learn transferable motion representations before adapting to sensor- and dataset-specific appearance.
    \item \textbf{Framework.} An architecture-agnostic framework that pretrains standard video backbones with an online generator whose targets and distractors share an appearance distribution, plus a disposable localization and multi-lag association objective.
    \item \textbf{Evidence.} Controlled transfer across two backbones, three benchmarks, and three tasks shows gains over supervised and self-supervised Kinetics-400 initialization, especially when single-frame appearance is weak; controlled probes test motion encoding under appearance shifts.
\end{itemize}
\space
\section{Related Work}
\label{sec:related_work}

\paragraph{Motion as a Primary Cue.}
Motion is one of the earliest grouping cues in human vision: Gestalt ``common fate''~\cite{wertheimer1923laws}, point-light displays~\cite{johansson1973visual}, and infant studies show that observers segment objects from coherent motion before using appearance~\cite{kellman1983perception,spelke1990principles}. In dim-target detection, track-before-detect and dynamic-programming methods~\cite{reed1983application,barniv1985dynamic} and astronomical shift-and-stack~\cite{shao2014finding} apply this idea by hand, accumulating evidence along candidate trajectories instead of thresholding single frames. In representation learning, motion has served as free supervision~\cite{agrawal2015learning,pathak2017learning}, and synthetic videos can pretrain video models~\cite{yu2024learning}. These methods either hard-code the motion model or learn general features for large, textured objects; MBA instead learns motion-first features for tiny, appearance-poor targets and transfers them as a standard backbone initialization.

\paragraph{Multi-Frame Tiny-Object Perception.}
Tiny objects provide limited spatial evidence: they occupy few pixels, have weak contrast, and are easily confused with background clutter. Multi-frame methods reduce this ambiguity with temporally complementary observations. Flow-guided feature aggregation aligns neighboring features to a reference frame~\cite{zhu2017flowguided}. For small objects, LSTFE-Net integrates short-term correspondence with long-term context~\cite{xiao2023lstfenet}, and MG-VTOD guides localization with motion-strength maps from registered sequences~\cite{yang2023video}. Infrared methods specialize further: DTUM encodes motion direction with direction-coded convolution~\cite{li2025directioncoded}, RFR combines recurrent propagation with deformable alignment and feature modulation~\cite{ying2025infrared}, and MISTNet uses implicit motion compensation and progressive feature distillation under challenging motion and clutter~\cite{gao2026mist}. These approaches show the value of temporal evidence, but their representations are generally learned within a specific architecture, dataset, and objective; MBA instead pretrains a transferable motion representation that can initialize different detection, segmentation, and tracking pipelines.

\paragraph{Motion and Temporal Representation Learning.}
Video backbones model time using 3D convolution or attention: R(2+1)D~\cite{tran2017closer}, TimeSformer~\cite{bertasius2021spacetime}, and Video Swin~\cite{liu2021video}. VideoMAE~\cite{tong2022videomae} and SiamMAE~\cite{gupta2023siamese} use masked reconstruction. Recent foundation models scale much further: the largest VideoMAE V2~\cite{wang2023videomae}, VideoPrism~\cite{zhao2024videoprism}, and InternVideo2~\cite{wang2024internvideo2} variants have 1--6B parameters and use million-scale, often multimodal data. They are not architecture-matched controls because of their scale and supervision; MBA instead fixes the backbone and pipeline, isolating motion-centric pretraining through point-scale localization and cross-frame association.

\paragraph{Synthetic Data and Motion-Centric Pretraining.}
Synthetic data enables controlled supervision of properties that are hard to annotate in real videos. FlowNet showed that training on the deliberately unrealistic FlyingChairs dataset transfers to real optical-flow benchmarks~\cite{dosovitskiy2015flownet}, and domain randomization showed that broad synthetic variation can promote transferable representations~\cite{tobin2017domain}. Kubric~\cite{greff2022kubric}, MOTSynth~\cite{fabbri2021motsynth}, and tiny-target datasets such as NUDT-MIRSDT, IRSatVideo-LEO, and MIST~\cite{li2025directioncoded,ying2025infrared,gao2026mist} use synthetic video mainly for training or evaluation in particular downstream settings. MBA instead generates synthetic video online specifically for pretraining, varying target scale, velocity, trajectory, camera motion, clutter, and appearance to learn a reusable temporal initialization.

MBA adopts point-based supervision inspired by CenterNet's center representation~\cite{zhou2019objects} and CenterTrack's displacement-based association~\cite{zhou2020tracking}, but its localization-and-association head is used only during pretraining and then discarded; only the motion-pretrained backbone is transferred. This separation of the temporary synthetic objective from downstream models distinguishes MBA from both task-specific temporal architectures and conventional synthetic-data training.
\space
\section{Methodology}
\label{sec:methodology}

Tiny objects often lack enough single-frame appearance for reliable recognition, yet their displacement can remain distinguishable when shape, texture, or intensity is ambiguous. Motion Before Appearance (MBA) is a synthetic pretraining framework that teaches an existing video backbone to localize and associate moving targets before adapting to their real appearance. It has three training-time components: an online procedural generator, the video backbone being pretrained, and a disposable localization-and-association head. Exact synthetic object identities and trajectories provide motion supervision without manual video annotation; afterward, only the backbone weights transfer to downstream detection, segmentation, or tracking models, changing their initialization without adding inference cost.

\subsection{Framework Overview}
\label{sec:framework_overview}

A multi-frame backbone $f_\theta$ maps a clip $\mathbf{X}=\{\mathbf{I}_{1},\ldots,\mathbf{I}_{T}\}$, with predictions defined on reference frame $T$, to features $\mathbf{Z}=f_\theta(\mathbf{X})$. MBA is backbone-agnostic: $\mathbf{Z}$ may be a multi-scale pyramid, a recurrent state, or a fused reference-frame representation.

During pretraining, an architecture-specific adapter $a_\phi$ and temporary head $h_\psi$ predict $\hat{\mathbf{Y}}=h_\psi(a_\phi(f_\theta(\mathbf{X})))$. We sample $\mathbf{z}\sim p(\mathbf{z})$ from hand-specified distributions over background, camera transformation, independent object motion, object appearance, visibility events, and sensor effects, and a fixed, non-learnable procedural renderer $G$ deterministically produces $(\mathbf{X},\mathbf{Y})=G(\mathbf{z})$; all randomness, including sensor noise, is contained in $\mathbf{z}$. $\mathbf{Y}$ provides exact per-frame centers, extents, binary motion classes, visibility, and identities/correspondences, from which subpixel-offset and visibility-masked association targets are formed. We minimize $\mathbb{E}_{\mathbf{z}\sim p(\mathbf{z})}[\mathcal{L}_{\mathrm{MBA}}(\hat{\mathbf{Y}},\mathbf{Y})]$ over $(\theta,\phi,\psi)$, discard $a_\phi$ and $h_\psi$, and transfer only the resulting backbone weights $\theta_{\mathrm{MBA}}$ (full formulation in Appendix~\ref{sec:app_formulation}).

\subsection{Procedural Motion World}
\label{sec:procedural_motion_world}

The generator does not imitate one sensor photorealistically; it varies the factors that determine how a tiny object moves and remains observable. We factorize a generated session into $\mathbf{z}=(\mathbf{z}_{\mathrm{bg}},\mathbf{z}_{\mathrm{cam}},\mathbf{z}_{\mathrm{mot}},\mathbf{z}_{\mathrm{app}},\mathbf{z}_{\mathrm{obs}},\mathbf{z}_{\mathrm{sensor}})$, representing the background, camera transformation, independent object motion, object appearance, visibility events, and sensor effects, respectively. The variables are sampled independently whenever possible to prevent the network from exploiting unintended correlations.

\paragraph{Camera and background motion.}
Each session uses one latent background from several procedural families (cloud-like clutter, spectral textures, gradients, ridges, cellular regions). A camera transformation $\mathcal{C}_t$ with translation, acceleration, rotation, zoom, and jitter moves it between frames, and sensor noise, sampled as part of $\mathbf{z}_{\mathrm{sensor}}$, is added afterward.

The rendered position of object $j$ at time $t$ is $\mathbf{p}_{j,t}=\mathcal{C}_t(\mathbf{p}_{j,0}+\mathbf{m}_j(t))$, where $\mathbf{m}_j(t)$ denotes motion relative to the scene. Camera-locked objects satisfy $\mathbf{m}_j(t)=0$, whereas independently moving objects follow nonzero trajectories. This construction exactly decomposes displacement into camera-induced and object-induced parts.

\paragraph{Appearance and observability.}
Each source has a persistent identity and independently sampled appearance (point-like, elliptical, polygonal, or irregular, with varying intensity, polarity, blur, and signal-to-clutter ratio). Targets may fade, disappear temporarily, or leave the field of view. Crucially, independently moving targets and camera-locked distractors share the same appearance distribution. Appearance therefore never reveals whether an object moves relative to the scene, so the network must use temporal evidence.

\paragraph{Motion and scale coverage.}
Trajectories range from linear to curved, elliptical, circular, accelerated, sinusoidal, and piecewise paths over a broad velocity range. Clips are rendered directly at each input resolution, and clip length and start frame vary. The generator returns exact centers, extents, identities, visibility, motion classes, and correspondences for every frame (details and samples in Appendix~\ref{sec:app_generator}).

\subsection{Instantiating MBA on Video Backbones}
\label{sec:mba_backbones}

We instantiate MBA on MViTv2-S~\cite{li2022mvitv2} and Slow-R50~\cite{feichtenhofer2019slowfast} with three minimal adaptations, shared by all initialization baselines. \textbf{Grayscale input.} Clips are single-channel. For Kinetics-400 initialization, we sum the first layer's RGB kernels into one channel, preserving its response to grayscale input. \textbf{Full temporal resolution.} The stem uses temporal stride one, preserving each frame's temporal position. For MViTv2-S, this replaces the patch embedding's default stride of two; merging neighboring frames could obscure a one-pixel displacement. \textbf{Reference-frame pyramid.} The newest-frame features from the four spatial stages form a P2--P5 pyramid at strides $\{4,8,16,32\}$. This interface feeds both the temporary head and downstream heads; no backbone layer is added, so the pretrained weights transfer directly.

\subsection{Localization-and-Association Objective}
\label{sec:motion_objective}

Synthetic center detection alone would not guarantee that the backbone learns temporal information: a sufficiently expressive network could localize visible objects using only their instantaneous appearance. MBA therefore combines reference-frame localization with association to multiple earlier observations.

The temporary head follows CenterNet~\cite{zhou2019objects} with CenterTrack-style displacement outputs~\cite{zhou2020tracking}. It merges the pyramid levels top-down and upsamples them once to output stride $s=2$, then predicts a center heatmap, subpixel center offsets, object extents, and displacements to earlier frames. We keep CenterNet's target construction, its penalty-reduced focal loss $\mathcal{L}_{\mathrm{focal}}$ ($\alpha=2$, $\beta=4$), and its offset and size regressions $\mathcal{L}_{\mathrm{offset}}$ and $\mathcal{L}_{\mathrm{size}}$, with three changes.

\paragraph{Motion-class heatmap.}
The heatmap has two channels, one per motion class (independent versus camera-locked), and each object's Gaussian is placed only in the channel of its class. The focal term therefore supervises localization and motion classification jointly. The Gaussian radius is $r_j=\lfloor\min(w_j,h_j)/(2s)\rfloor$ for an object of extent $(w_j,h_j)$, so objects smaller than $2s$ pixels mark a single cell.

\paragraph{Multi-lag association.}
CenterTrack predicts a displacement to the previous frame only; our head predicts displacement maps $\hat{\mathbf{D}}^{(k)}$ to every earlier frame $T-k$, $k=1,\ldots,K$, with $K=T-1$. For object $j$ with reference center $\mathbf{c}_{j,T}$ and output cell $\tilde{\mathbf{c}}_j=\lfloor\mathbf{c}_{j,T}/s\rfloor$, the lag-$k$ target is $\mathbf{d}_{j}^{(k)}=(\mathbf{c}_{j,T-k}-\mathbf{c}_{j,T})/s$. Let $\mathcal{P}$ be the set of pairs $(j,k)$ for which object $j$ is visible in both frames $T$ and $T-k$. The association loss averages over all valid pairs and lags jointly,
\begin{equation}
\mathcal{L}_{\mathrm{assoc}}=\frac{1}{|\mathcal{P}|}\sum_{(j,k)\in\mathcal{P}}\rho\big(\hat{\mathbf{D}}^{(k)}(\tilde{\mathbf{c}}_j)-\mathbf{d}_j^{(k)}\big),
\end{equation}
so association is supervised only when the same object is observable at both temporal positions.

\paragraph{Robust regression.}
All regression terms use the smooth-$\ell_1$ penalty $\rho$ instead of CenterNet's $\ell_1$, averaged over the two coordinates: $\rho(\mathbf{r})=\frac{1}{2}\sum_{q}\varphi(r_q)$, with $\varphi(r)=\frac{1}{2}r^2$ if $|r|<1$ and $|r|-\frac{1}{2}$ otherwise.

The pretraining objective is
\begin{equation}
\begin{split}
\mathcal{L}_{\mathrm{MBA}}={}&
\mathcal{L}_{\mathrm{focal}}
+\lambda_{\mathrm{off}}\mathcal{L}_{\mathrm{offset}}\\
&+\lambda_{\mathrm{size}}\mathcal{L}_{\mathrm{size}}
+\lambda_{\mathrm{assoc}}\mathcal{L}_{\mathrm{assoc}},
\end{split}
\end{equation}
with $\lambda_{\mathrm{off}}=0.5$, $\lambda_{\mathrm{size}}=0.1$, and $\lambda_{\mathrm{assoc}}=0.5$. Complete definitions of all terms are given in Appendix~\ref{sec:app_formulation}.

Association forces the representation to encode how each object has moved, and the motion-class objective requires it to separate camera-induced displacement from independent object motion; the ablations in Sec.~\ref{sec:ablation} identify association and the shared-appearance generator as the main sources of motion encoding, while supervising several lags beyond the adjacent frame refines longer-range displacement. The head is purely a pretraining instrument: its parameters, multi-scale adapter, and predictions are not used by the downstream model.

\subsection{Transfer to Downstream Tasks}
\label{sec:downstream_transfer}

After pretraining, $\theta_{\mathrm{MBA}}$ initializes the same backbone in a downstream model, $\hat{\mathbf{Y}}_{\mathrm{real}}=q_\omega(b_\eta(f_{\theta_{\mathrm{MBA}}}(\mathbf{X}_{\mathrm{real}})))$, where $b_\eta$ is an optional bridge and $q_\omega$ the original segmentation, detection, or tracking head. The full backbone remains trainable, so MBA is an initialization, not a frozen feature extractor. Controlled comparisons fix the downstream architecture, data split, augmentation, schedule, evaluation, and seed and change only the initialization; MBA adds no inference module, downstream parameter, or real annotation.
\space
\section{Experiments}
\label{sec:experiments}

We ask four questions: (1) Does MBA improve a fixed video backbone over random, supervised, and self-supervised initialization? (2) Does it transfer across segmentation, detection, and tracking? (3) Do gains extend across backbones, heads, and target domains? (4) Do the resulting weights encode motion beyond appearance?

\begin{table*}[t]
    \centering
    \small
    \setlength{\tabcolsep}{7pt}
    \renewcommand{\arraystretch}{1.15}
    \begin{tabular}{@{}lcccccccc@{}}
        \toprule
        & \multicolumn{4}{c}{MIST} & \multicolumn{4}{c}{MIST-Hard} \\
        \cmidrule(lr){2-5}\cmidrule(l){6-9}
        Method & mIoU\,$\uparrow$ & nIoU\,$\uparrow$ & $P_d$\,$\uparrow$ & $F_a$\,$\downarrow$ & mIoU\,$\uparrow$ & nIoU\,$\uparrow$ & $P_d$\,$\uparrow$ & $F_a$\,$\downarrow$ \\
        \midrule
        LMAFormer~\cite{huang2024lmaformer} & 32.12 & 29.53 & 92.28 & 5.43 & 31.56 & 28.11 & 87.55 & 6.83 \\
        ResUNet-DTUM~\cite{li2025directioncoded} & 51.33 & 59.52 & 92.18 & 49.72 & 38.03 & 43.67 & 86.80 & 90.90 \\
        DNANet-RFR~\cite{ying2025infrared} & 63.46 & 61.17 & 90.07 & 7.34 & 47.58 & 43.44 & 80.01 & 18.14 \\
        ResUNet-RFR~\cite{ying2025infrared} & 64.45 & 61.64 & 90.09 & 7.84 & 52.64 & 45.95 & 80.06 & 9.50 \\
        MISTNet~\cite{gao2026mist} & 70.48 & 66.43 & 94.83 & 2.49 & 61.14 & 53.95 & 90.15 & 2.41 \\
        \midrule
        MViTv2-S (K400) & 72.44 & 67.77 & 96.55 & 1.57 & 65.26 & 57.67 & 93.59 & \textbf{2.13} \\
        MViTv2-S (\textbf{MBA}) & 73.22 & 68.40 & 97.74 & \textbf{1.47} & 66.36 & 58.50 & 96.15 & 2.98 \\
        MViTv2-S (K400 + \textbf{MBA}) & \textbf{73.55} & \textbf{68.85} & \textbf{98.18} & 2.05 & \textbf{68.04} & \textbf{59.97} & \textbf{96.85} & 2.35 \\
        \bottomrule
    \end{tabular}
    \caption{Comparison on MIST and MIST-Hard. Published baselines are reproduced from the MIST benchmark~\cite{gao2026mist} under its official protocol. All MViTv2-S rows use the MISTNet PDD decoder and segmentation head with identical training and differ only in initialization: Kinetics-400 supervised, MBA from random weights, or Kinetics-400 followed by MBA. $F_a$ is in units of $10^{-6}$.}
    \label{tab:mist_results}
\end{table*}

\begin{table*}[t]
    \centering
    \small
    \setlength{\tabcolsep}{4pt}
    \renewcommand{\arraystretch}{1.15}
    \begin{tabular}{@{}lcccccccccc@{}}
        \toprule
        & & \multicolumn{4}{c}{Detection} & \multicolumn{5}{c}{Tracking} \\
        \cmidrule(lr){3-6}\cmidrule(lr){7-11}
        Method & Input size & AP $\uparrow$ & Prec.\ $\uparrow$ & Rec.\ $\uparrow$ & F1 $\uparrow$ & Prec.\ $\uparrow$ & Rec.\ $\uparrow$ & F1 $\uparrow$ & MOTA $\uparrow$ & IDF1 $\uparrow$ \\
        \midrule
        OrbitTrack~\cite{jeong2025orbittrack} & $768^2$ & 78.67 & -- & -- & -- & \textbf{97.20} & 74.20 & 84.20 & 71.44 & 81.90 \\
        OrbitTrack$^\dagger$ & $768^2$ & 79.20 & 91.08 & 71.88 & 80.34 & 96.02 & 75.37 & 84.45 & 71.36 & 81.63 \\
        \midrule
        MViTv2-S (K400) + OrbitTrack head & $512^2$ & 80.60 & 87.35 & 76.31 & 81.45 & 92.05 & 76.73 & 83.69 & 68.98 & 80.13 \\
        MViTv2-S (\textbf{MBA}) + OrbitTrack head & $512^2$ & 88.00 & \textbf{92.45} & 81.11 & \textbf{86.41} & 89.70 & \textbf{85.73} & 87.67 & 74.39 & 82.38 \\
        MViTv2-S (K400 + \textbf{MBA}) + OrbitTrack head & $512^2$ & \textbf{88.60} & 90.81 & \textbf{81.62} & 85.97 & 92.73 & 85.07 & \textbf{88.74} & \textbf{76.96} & \textbf{83.14} \\
        \bottomrule
    \end{tabular}
    \caption{Detection and multi-object tracking on DUST. $\dagger$: our OrbitTrack reimplementation. MViTv2-S variants keep the OrbitTrack head and multi-scale feature interface with identical training and differ only in initialization (Kinetics-400 supervised, MBA from random weights, or Kinetics-400 followed by MBA); their checkpoint (among the last three) and confidence threshold are selected on the training sequences, separately for detection and tracking, and test sequences are used only for reporting.}
    \label{tab:dust_results}
\end{table*}

\subsection{Experimental Setup}
\label{sec:experimental_setup}

\paragraph{MIST.}
MIST~\cite{gao2026mist} is a semi-synthetic multi-frame infrared benchmark whose engine, independent of MBA's generator, blends rendered moving targets into real infrared backgrounds, giving weak targets, complex motion, and limited appearance. We report MIST-All and MIST-Hard; the latter emphasizes sequences with weaker target evidence and stronger background interference, where temporal information matters most.

\paragraph{DUST.}
DUST~\cite{suthakar2026onorbit} contains 1,378 real on-orbit near-infrared frames with 4,237 manually verified resident space objects (RSOs) against dense stellar backgrounds. Following OrbitTrack~\cite{jeong2025orbittrack}, we train on its 10 training sequences (500 frames) and evaluate on its 12 test sequences (878 frames). RSOs and stars both appear as few-pixel points, so motion across frames is the main cue separating them.

\paragraph{ITSDT-15K.}
ITSDT-15K~\cite{duan2024tripledomain} contains $640\times480$ infrared UAV videos of dim, small moving vehicles. Following Tridos~\cite{duan2024tripledomain}, we train on the standard 10K frames of sequences 1--40, select checkpoints by F1 on sequences 41--57 (annotated but excluded from the standard training list), and report results on the 5K test frames of sequences 58--70 and 81--87.

\paragraph{Metrics.}
On MIST we report mIoU, nIoU, probability of detection $P_d$, and false-alarm rate $F_a$ ($10^{-6}$). On ITSDT-15K we report COCO mAP$_{50}$ and precision, recall, and F1 at IoU 0.5, computed with the Tridos evaluator~\cite{duan2024tripledomain}. On DUST we report detection AP at an IoU matching threshold of 0.01, following OrbitTrack's reference implementation~\cite{jeong2025orbittrack}, detection F1, and tracking precision, recall, F1, MOTA, and IDF1; detection and tracking checkpoints are selected independently.

\paragraph{MBA pretraining.}
We pretrain MViTv2-S and Slow-R50 from random or Kinetics-400 supervised weights~\cite{kay2017kinetics} for 60k AdamW steps on eight L40 GPUs (learning rates $3\times10^{-4}$ for the backbone and $10^{-3}$ for the head, weight decay 0.05, EMA 0.9999), on 3--7-frame clips at 256--512 pixels with 1--32-pixel objects, and transfer the EMA backbone with the best synthetic-validation detection F1 (all settings in Appendix~\ref{sec:app_impl}).

\paragraph{Downstream training.}
Unless stated otherwise, we fine-tune end-to-end on 5-frame clips. Controlled comparisons fix the backbone architecture, decoder, prediction head, augmentation, optimizer, learning-rate schedule, duration, and random seed, and change only the initialization: random; Kinetics-400 supervised (K400); Kinetics-400 self-supervised (MaskFeat~\cite{wei2022maskfeat} for MViTv2-S and $\rho$BYOL~\cite{feichtenhofer2021largescale} for Slow-R50); MBA from random weights (MBA); or MBA continued from K400 (K400+MBA). Reported results from prior work provide context but are not architecture-matched controls.

\subsection{Multi-Frame Tiny-Object Segmentation}
\label{sec:mist_experiments}

\begin{figure*}[t]
  \centering
  \includegraphics[width=0.74\textwidth]{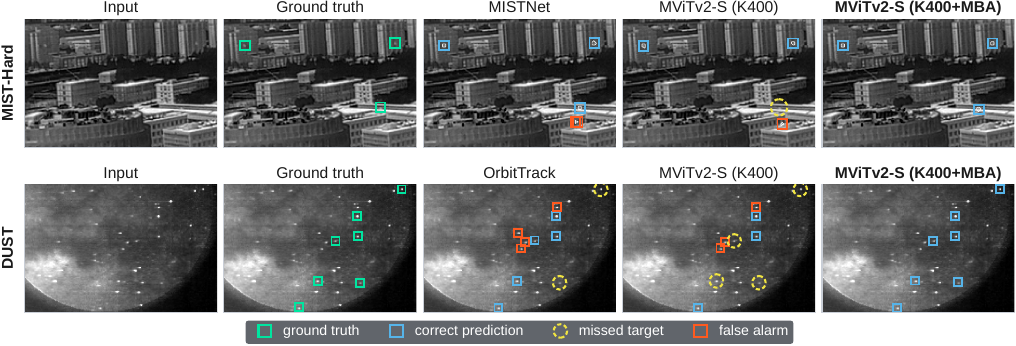}
  \caption{\textbf{Qualitative comparison.}
  Reference frames from MIST-Hard (top) and DUST (bottom), ground truth, each benchmark's published baseline (MISTNet~\cite{gao2026mist}; our OrbitTrack reimplementation~\cite{jeong2025orbittrack}), and MViTv2-S with the same heads initialized from K400 or K400+MBA (green: ground truth; blue: correct; yellow circles: missed; orange: false alarms). On MIST-Hard, MISTNet and K400 fire on bright building structure and K400 misses a target; on DUST, OrbitTrack and K400 miss several targets and fire on nearby stars. K400+MBA recovers every target in both scenes without false alarms.}
  \label{fig:qualitative}
\end{figure*}

We first evaluate MBA on MIST, where single frames often provide insufficient appearance for target separation. A lightweight top-down bridge maps MViTv2-S multi-scale features to the four-level PDD decoder and segmentation head of MISTNet~\cite{gao2026mist}; all MViTv2-S variants share this bridge, decoder, head, and training recipe, and only initialization differs. Figure~\ref{fig:qualitative} shows representative scenes.

Table~\ref{tab:mist_results} shows that K400+MBA improves mIoU, nIoU, and $P_d$ on both splits. On MIST-Hard, mIoU rises from 65.26 to 68.04 and $P_d$ from 93.59 to 96.85, versus a 1.11-point mIoU gain on MIST-All, so MBA helps most when appearance is unreliable. K400+MBA also exceeds the reported MISTNet result on every metric of both splits; because MISTNet has a different encoder, this establishes competitiveness but does not isolate pretraining (see Sec.~\ref{sec:init_comparison} for the controlled comparison). Response maps (Fig.~\ref{fig:response_maps}, Appendix~\ref{sec:app_qualitative}) show that K400+MBA concentrates on the targets, whereas K400 responds to road edges and building facades.

\subsection{Detection and Multi-Object Tracking}
\label{sec:dust_experiments}

\begin{table}[t]
    \centering
    \small
    \setlength{\tabcolsep}{3.5pt}
    \renewcommand{\arraystretch}{1.15}
    \begin{tabular}{@{}lcccc@{}}
        \toprule
        Method & mAP$_{50}$\,$\uparrow$ & Prec.\,$\uparrow$ & Rec.\,$\uparrow$ & F1\,$\uparrow$ \\
        \midrule
        SSTNet~\cite{chen2024sstnet} & 77.30 & 92.49 & 84.32 & 88.22 \\
        STME~\cite{peng2025moving} & 77.33 & 92.42 & 84.35 & 88.21 \\
        TMP~\cite{zhu2024tmp} & 77.73 & 92.97 & 84.74 & 88.67 \\
        MoPKL~\cite{chen2025motion} & 79.78 & 93.29 & 86.80 & 89.92 \\
        Tridos~\cite{duan2024tripledomain} & 80.41 & 90.71 & \textbf{90.60} & 90.65 \\
        iMoPKL~\cite{chen2025languagedriven} & 80.67 & 92.28 & 88.50 & 90.35 \\
        \midrule
        MViTv2-S (K400) & 81.86 & 93.73 & 88.01 & 90.78 \\
        MViTv2-S (\textbf{MBA}) & 83.41 & 94.33 & 89.83 & 92.02 \\
        MViTv2-S (K400 + \textbf{MBA}) & \textbf{84.43} & \textbf{96.45} & 88.89 & \textbf{92.52} \\
        \bottomrule
    \end{tabular}
    \caption{Detection on the ITSDT-15K test set (Tridos protocol~\cite{duan2024tripledomain}); published baselines are from prior work. All methods use the YOLOX detection head~\cite{ge2021yolox}; ours differ in backbone and training recipe, and the K400 and K400+MBA rows only in initialization.}
    \label{tab:itsdt}
\end{table}

\begin{table*}[t]
    \centering
    \small
    \setlength{\tabcolsep}{12pt}
    \renewcommand{\arraystretch}{1.15}
    \begin{tabular}{@{}lcccc@{}}
        \toprule
        & \multicolumn{2}{c}{MIST} & \multicolumn{2}{c}{DUST} \\
        \cmidrule(lr){2-3}\cmidrule(l){4-5}
        Initialization & All mIoU\,$\uparrow$ & Hard mIoU\,$\uparrow$ & Det.\ F1\,$\uparrow$ & Track.\ F1\,$\uparrow$ \\
        \midrule
        \multicolumn{5}{@{}l}{\emph{MViTv2-S}~\cite{li2022mvitv2}} \\
        \quad Random                                          & 66.24 & 52.73 & 71.72 & 71.06 \\
        \quad K400 supervised~\cite{kay2017kinetics}          & 72.44 & 65.26 & 81.45 & 83.69 \\
        \quad MaskFeat~\cite{wei2022maskfeat} (K400, self-sup.) & 71.54 & 63.88 & 81.08 & 84.39 \\
        \quad \textbf{MBA}                                             & 73.22 & 66.36 & \textbf{86.41} & 87.67 \\
        \quad K400 + \textbf{MBA}                                      & \textbf{73.55} & \textbf{68.04} & 85.97 & \textbf{88.74} \\
        \midrule
        \multicolumn{5}{@{}l}{\emph{Slow-R50}~\cite{feichtenhofer2019slowfast}} \\
        \quad Random                                          & 60.41 & 47.05 & 70.69 & 67.45 \\
        \quad K400 supervised~\cite{kay2017kinetics}          & 66.75 & 55.65 & 75.44 & 76.22 \\
        \quad $\rho$BYOL~\cite{feichtenhofer2021largescale} (K400, self-sup.) & 65.28 & 55.74 & 72.42 & 70.06 \\
        \quad \textbf{MBA}                                             & 68.86 & 58.13 & 74.26 & 77.20 \\
        \quad K400 + \textbf{MBA}                                      & \textbf{69.92} & \textbf{61.34} & \textbf{77.75} & \textbf{79.06} \\
        \bottomrule
    \end{tabular}
    \caption{\textbf{Effect of backbone initialization.} Per dataset, rows share the head and recipe (MISTNet PDD on MIST; OrbitTrack head on DUST) and differ only in initialization. DUST checkpoints and thresholds use the training sequences (Appendix~\ref{sec:app_dust}); Slow-R50 DUST models use 8 of 10 training sequences. Bold: best per backbone.}
    \label{tab:init_ablation}
\end{table*}

\begin{table*}[t]
  \centering
  \small
  \setlength{\tabcolsep}{6pt}
  \renewcommand{\arraystretch}{1.15}
  \begin{tabular}{@{}ll cc cc c c cc@{}}
    \toprule
    & & \multicolumn{6}{c}{Synthetic} & \multicolumn{2}{c}{MIST} \\
    \cmidrule(lr){3-8}\cmidrule(l){9-10}
    & & \multicolumn{2}{c}{Motion AUC\,$\uparrow$} & \multicolumn{2}{c}{Velocity $R^2$\,$\uparrow$} & No-motion & Objectness & \multicolumn{2}{c}{Vel.\ $R^2$\,$\uparrow$} \\
    \cmidrule(lr){3-4}\cmidrule(lr){5-6}\cmidrule(l){9-10}
    Backbone & Initialization & seen & unseen & seen & unseen & AUC & AUC (unseen) & All & Hard \\
    \midrule
    MViTv2-S & K400 supervised       & 0.78 & 0.76 & 0.32 & $-$0.01 & 0.55 & 0.99 & 0.17 & $-$0.01 \\
             & MaskFeat (K400 SSL)   & 0.80 & 0.81 & 0.62 & 0.58 & 0.55 & 0.99 & 0.35 & 0.23 \\
             & MBA (from K400)       & 1.00 & 0.96 & 0.97 & 0.85 & 0.53 & 0.99 & \textbf{0.90} & \textbf{0.84} \\
             & MBA (from scratch)    & 1.00 & \textbf{0.97} & 0.97 & \textbf{0.88} & 0.52 & 0.99 & \textbf{0.90} & 0.83 \\
    \midrule
    Slow-R50 & K400 supervised       & 0.67 & 0.64 & 0.15 & $-$0.16 & 0.52 & 0.99 & 0.04 & 0.00 \\
             & $\rho$BYOL (K400 SSL) & 0.69 & 0.58 & 0.15 & $-$0.61 & 0.50 & 0.95 & 0.11 & 0.02 \\
             & MBA (from K400)       & 0.99 & 0.83 & 0.97 & 0.84 & 0.51 & 0.99 & \textbf{0.80} & \textbf{0.72} \\
             & MBA (from scratch)    & 0.98 & \textbf{0.89} & 0.97 & \textbf{0.88} & 0.51 & 0.99 & \textbf{0.80} & \textbf{0.72} \\
    \bottomrule
  \end{tabular}
  \caption{\textbf{Frozen-backbone motion probes.} Synthetic probes are fit on training appearance and tested on \emph{seen} or \emph{unseen} (letters, new backgrounds) clips; no-motion repeats the newest frame. MIST probes are fit on training and tested on validation sequences and MIST-Hard. Bold: best unseen/MIST value per backbone.}
  \label{tab:motion_probe}
\end{table*}

\paragraph{OrbitTrack.}We retain the OrbitTrack~\cite{jeong2025orbittrack} detection-and-tracking head with MViTv2-S as its feature extractor; all variants share the P2--P5 interface, head, tracking procedure, and training recipe, and only backbone initialization differs. Our OrbitTrack reimplementation (OrbitTrack$^\dagger$) closely matches the reported results (Table~\ref{tab:dust_results}). With its head fixed, MBA improves detection and tracking. Relative to K400, detection AP rises from 80.60 to 88.00 with MBA and to 88.60 with K400+MBA, and both precision and recall improve (from 87.35 and 76.31 to 90.81--92.45 and 81.11--81.62), consistent with better use of temporal cues for DUST's weak, visually ambiguous targets. MBA also raises tracking F1, MOTA, and IDF1, consistent with more complete trajectories. Despite operating at $512\times512$ rather than OrbitTrack's $768\times768$, both MBA variants exceed OrbitTrack$^\dagger$ in AP, tracking F1, MOTA, and IDF1. DUST has no separate validation split, so for every initialization we select the checkpoint (among the last three) and confidence threshold on the training sequences and use the test sequences only for reporting; AP does not depend on the threshold (Appendix~\ref{sec:app_dust}).

\paragraph{ITSDT-15K.} We further evaluate detection of dim, small moving vehicles on ITSDT-15K (Table~\ref{tab:itsdt}), using the same YOLOX detection head~\cite{ge2021yolox} as all listed methods; only the backbone and training recipe differ. Over K400 initialization, K400+MBA improves mAP$_{50}$ from 81.86 to 84.43 and F1 from 90.78 to 92.52, and it exceeds all listed published methods in mAP$_{50}$, precision, and F1; Tridos retains the highest recall.

\subsection{Comparison with Other Initializations}
\label{sec:init_comparison}

\begin{figure*}[t]
  \centering
  \includegraphics[width=0.74\textwidth]{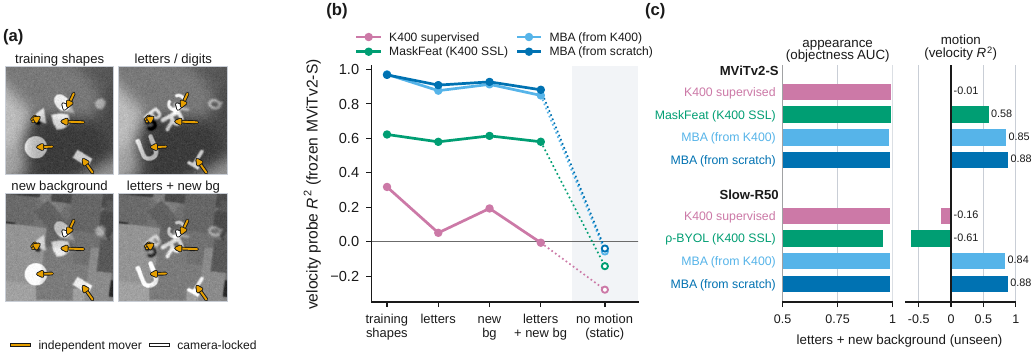}
  \caption{\textbf{MBA encodes motion independently of appearance.} (a) Paired renderings share trajectories while shape and background change. (b) MViTv2-S linear velocity probes fit on the training appearance, evaluated unchanged on the seen appearance (\emph{training shapes}), letters, new backgrounds, both shifts combined, and a static input repeating the newest frame. (c) Objectness and velocity probes on the combined unseen set for MViTv2-S and Slow-R50 initializations: appearance is decodable from all pretrained backbones, whereas MBA yields stronger linear velocity decoding under the tested appearance shifts than the evaluated Kinetics-400 initializations.}
  \label{fig:motion_probe}
\end{figure*}

\begin{table*}[t]
  \centering
  \small
  \setlength{\tabcolsep}{6pt}
  \renewcommand{\arraystretch}{1.15}
  \begin{tabular}{@{}l c ccc c cc@{}}
    \toprule
    & \multicolumn{5}{c}{Synthetic (unseen split)} & \multicolumn{2}{c}{MIST} \\
    \cmidrule(lr){2-6}\cmidrule(l){7-8}
    & Motion & \multicolumn{3}{c}{Velocity $R^2$\,$\uparrow$} & Object. & \multicolumn{2}{c}{Vel.\ $R^2$\,$\uparrow$} \\
    \cmidrule(lr){3-5}\cmidrule(l){7-8}
    Variant & AUC\,$\uparrow$ & lag 1 & 5-frame & own & AUC\,$\uparrow$ & All & Hard \\
    \midrule
    Full MBA (15k) & 0.98 & 0.90 & 0.92 & 0.85 & 0.99 & 0.84 & 0.74 \\
    \midrule
    \multicolumn{8}{@{}l}{\emph{Pretraining objective}} \\
    \quad single lag ($K{=}1$) & 0.98\dN{0.00} & 0.91\dN{$+$0.01} & 0.88\dN{$-$0.04} & 0.85\dN{0.00} & 0.99\dN{0.00} & 0.82\dN{$-$0.02} & 0.71\dN{$-$0.03} \\
    \quad no association & 0.97\dN{$-$0.01} & 0.74\dM{$-$0.16} & 0.72\dM{$-$0.20} & 0.68\dM{$-$0.17} & 0.98\dN{$-$0.01} & 0.71\dS{$-$0.13} & 0.56\dM{$-$0.18} \\
    \midrule
    \multicolumn{8}{@{}l}{\emph{Generator}} \\
    \quad separate looks & 0.78\dM{$-$0.20} & 0.88\dN{$-$0.02} & 0.89\dN{$-$0.03} & 0.79\dS{$-$0.06} & 0.99\dN{0.00} & 0.84\dN{0.00} & 0.75\dN{$+$0.01} \\
    \quad no distractors & 0.75\dM{$-$0.23} & 0.88\dN{$-$0.02} & 0.90\dN{$-$0.02} & 0.75\dS{$-$0.10} & 0.98\dN{$-$0.01} & 0.82\dN{$-$0.02} & 0.72\dN{$-$0.02} \\
    \quad no ego-motion  & 0.75\dM{$-$0.23} & 0.84\dS{$-$0.06} & 0.85\dS{$-$0.07} & 0.70\dM{$-$0.15} & 0.99\dN{0.00} & 0.81\dN{$-$0.03} & 0.68\dS{$-$0.06} \\
    \midrule
    static frames & 0.61\dL{$-$0.37} & 0.01\dL{$-$0.89} & 0.04\dL{$-$0.88} & $-$0.02\dL{$-$0.87} & 0.97\dN{$-$0.02} & 0.23\dL{$-$0.61} & 0.10\dL{$-$0.64} \\
    \bottomrule
  \end{tabular}
  \caption{\textbf{MBA pretraining ablations.} MViTv2-S variants pretrained from scratch for 15k steps with one factor modified, probed as in Table~\ref{tab:motion_probe} on the unseen synthetic split and MIST validation sequences (definitions in Appendix~\ref{sec:app_probe}). Small numbers: change from the full model; \emph{own}: camera-compensated displacement. One run per variant.}
  \label{tab:ablation}
\end{table*}

Table~\ref{tab:init_ablation} holds the backbone, downstream heads, and recipes fixed. MBA outperforms supervised and self-supervised Kinetics-400 initialization in every comparison except Slow-R50 detection F1 on DUST, where MBA from random weights trails supervised K400 (74.26 vs.\ 75.44); continuing from K400 with MBA gives the best Slow-R50 result on every metric. On MIST-Hard, Slow-R50 with MBA from random weights reaches 58.13 mIoU, versus 55.65 for supervised K400 and 55.74 for $\rho$BYOL, and K400+MBA reaches 61.34. On DUST, both MViTv2-S MBA variants improve detection F1 by 4.5--5.0 points and tracking F1 by 4.0--5.1 points over K400. These comparisons support MBA's motion-centric objective but do not isolate pretraining-data volume.

\subsection{Motion Probes on Frozen Backbones}
\label{sec:motion_probe}

Downstream gains could also stem from exposure to synthetic tiny objects, so we test question~(4) directly: do frozen weights linearly encode how objects move after appearance changes? Since the synthetic probe data come from MBA's generator, this tests whether MBA solves its objective through motion rather than memorized appearance.

\paragraph{Setup.}
We render a fixed benchmark with MBA's generator ($384\times384$, $T{=}5$) from seeds disjoint from pretraining. Probes are fit on 2{,}000 clips with training shapes and backgrounds and tested on 600 paired clips with 12--32 pixel objects that share trajectories and noise but change appearance: \emph{seen}, letters and digits, unseen backgrounds, and both combined (\emph{unseen}). Each backbone is frozen at its downstream initialization; newest-frame P2--P5 features at each object center feed a logistic probe for independent versus camera-locked motion (motion AUC) and a ridge probe for lag-1 displacement (velocity $R^2$). Controls repeat the newest frame (\emph{static}), permute earlier frames (\emph{shuffled}), or probe objectness. On benchmark data, we fit the velocity probe on the official MIST training sequences and test it on all validation sequences and the MIST-Hard subset, with targets from annotated box centers (Appendix~\ref{sec:app_probe}).

\paragraph{Results.}
Under the combined shift, MBA retains strong motion decoding on both backbones (Table~\ref{tab:motion_probe}, Fig.~\ref{fig:motion_probe}): unseen motion AUC is 0.96--0.97 for MViTv2-S and 0.83--0.89 for Slow-R50, and velocity $R^2$ is 0.84--0.88. The Kinetics-400 initializations lose most of their velocity signal once appearance changes: supervised K400 falls from 0.32 to $-0.01$ on MViTv2-S and from 0.15 to $-0.16$ on Slow-R50, and $\rho$BYOL falls to $-0.61$. Negative $R^2$ indicates performance below a constant mean-velocity predictor. The degradation under paired appearance changes is consistent with appearance-sensitive velocity decoding. MaskFeat keeps a moderate signal (0.62 to 0.58). The pattern holds on benchmark data: on MIST, frozen MBA features predict target velocity with $R^2{=}0.90$ on MViTv2-S (0.83--0.84 on MIST-Hard) and 0.80 on Slow-R50 (0.72), versus 0.35 for MaskFeat, 0.17 for supervised K400 ($-0.01$ on MIST-Hard), and at most 0.11 for the Slow-R50 Kinetics-400 initializations.

\paragraph{Controls.}
Repeating the newest frame drops every motion probe to chance (AUC 0.50--0.55) and every MIST velocity probe to $R^2{\le}0$. Removing temporal variation substantially degrades the trained probes, supporting their use of temporal information. Shuffling the earlier frames lowers unseen MBA motion AUC by 0.12--0.18 but changes the Kinetics-400 initializations by at most 0.04, so only the MBA signal depends on coherent trajectories. Objectness stays at 0.95--0.99 for all pretrained models (Fig.~\ref{fig:motion_probe}(c)). Objectness remains readily decodable across initializations, while velocity decoding is substantially stronger after MBA. The synthetic results hold under a controlled appearance shift within MBA's generator family; the MIST probe shows that velocity decoding carries over to another engine's targets on real backgrounds, but not to captured targets or motion classification.

\subsection{Ablation Study}
\label{sec:ablation}

We ablate MBA with the probes of Sec.~\ref{sec:motion_probe} (Table~\ref{tab:ablation}), adding \emph{5-frame} and camera-compensated (\emph{own}) displacement targets. Each variant is an MViTv2-S pretrained for 15k steps with one factor changed; \emph{Full MBA (15k)} already matches the 60k-step models of Table~\ref{tab:motion_probe} on the synthetic probes but trails them on MIST (0.84 vs.\ 0.90).

Table~\ref{tab:ablation} reveals two failure modes. First, simplifying the generator degrades the separation of independent from camera-locked motion: \emph{separate looks}, \emph{no distractors}, or \emph{no ego-motion} lowers motion AUC by 0.20--0.23 (to K400 levels), whereas lag-1 velocity drops by at most 0.06; without them, appearance or raw pixel shifts identify targets during pretraining, so the backbone can skip scene-relative motion, consistent with the 0.06--0.15 drop in \emph{own} velocity. Second, ablating the objective impairs velocity encoding: \emph{no association} preserves motion AUC (0.97) but reduces all velocity $R^2$ metrics by 0.16--0.20, while a \emph{single lag ($K{=}1$)} costs only 0.04 on 5-frame displacement, within single-run noise, so extra lags only refine longer-range displacement. \emph{Static frames} fail at both tasks (0.61 AUC, $R^2{\approx}0$): synthetic exposure alone does not teach motion. Objectness stays $\ge 0.97$, so differences are not due to object visibility. In short, the generator teaches \emph{which} objects move, and association \emph{how}.

On MIST, the velocity probe confirms the objective finding: removing association lowers velocity $R^2$ by 0.13 (0.18 on MIST-Hard) and static frames remove most signal, whereas generator variants, which target \emph{which} objects move, change it by at most 0.03 (0.06), within single-run noise.

\section{Conclusion}
\label{sec:conclusion}

Across two backbones, three datasets, and three tasks, MBA beats random, supervised, and self-supervised K400 initialization, most where single-frame appearance is least reliable, and decodes motion better under appearance shifts. MBA is reusable at three levels: its checkpoints keep standard MViTv2-S and Slow-R50 architectures and directly replace Kinetics-400 weights; its motion-before-appearance principle suits targets too small for reliable appearance, as in infrared, long-range, or space surveillance; and its label-free framework can pretrain other backbones on synthetic motion matched to a new sensor. Its two stages loosely echo motion and object pathways in vision~\cite{ungerleider1982two,goodale1992separate}, without biological claims.

\paragraph{Limitations.} Multiple seeds would better quantify small single-run gains such as 1.11 mIoU on the easier MIST split, where K400 has a slightly lower false-alarm rate; on DUST, Slow-R50 with MBA from random weights trails supervised K400 in detection F1. RGB videos are future work.
\space

{
    \small
    \bibliographystyle{natfullname}
    \bibliography{main}
}

\appendix
\clearpage
\twocolumn[
  \centering
  {\Large\bfseries Appendix\par}
  \vspace{1.5em}
] %
\renewcommand{\thesection}{\Alph{section}}
\counterwithin{figure}{section}
\counterwithin{table}{section}

\section{Generator Details}
\label{sec:app_generator}

\begin{figure*}[t]
  \centering
  \includegraphics[width=\textwidth]{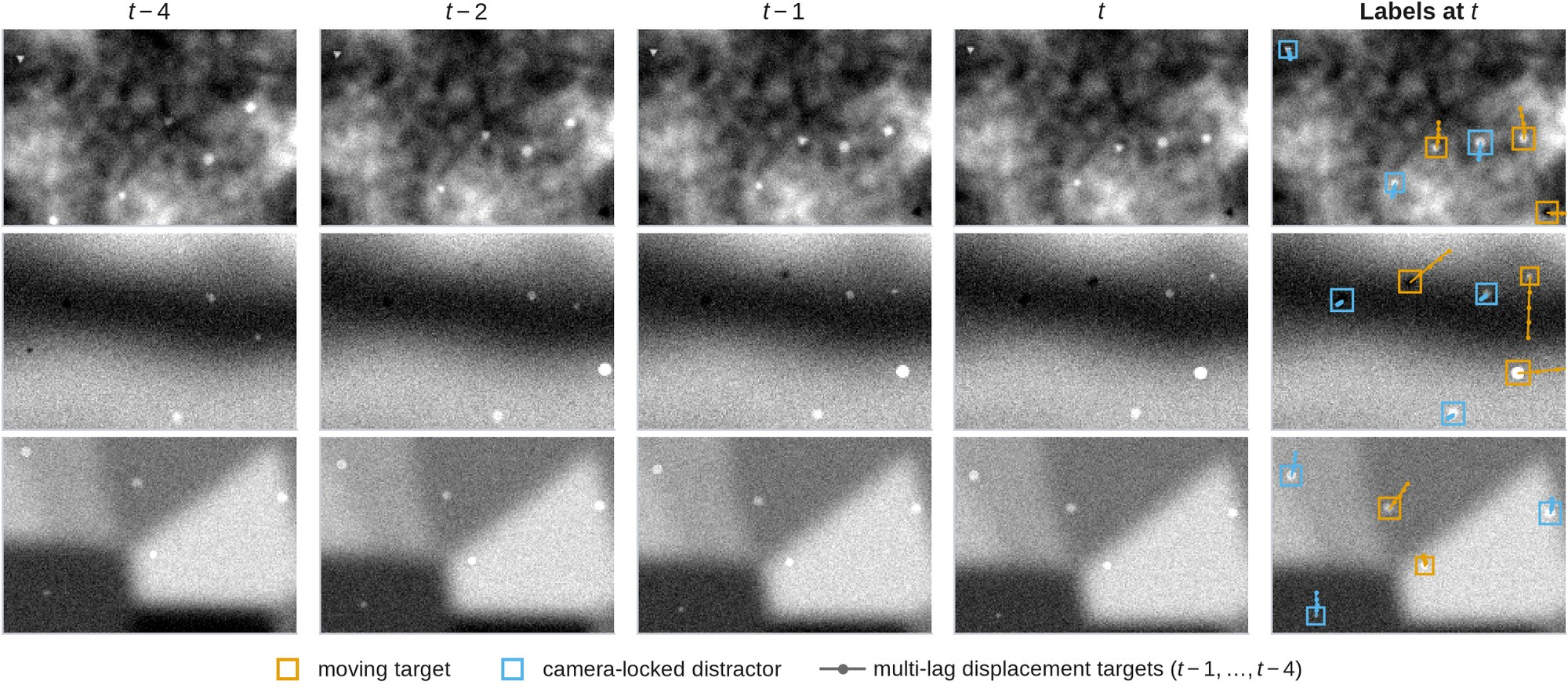}
  \caption{\textbf{Samples and supervision from the procedural motion world.}
  Each row shows a generated clip with a different background family and camera
  motion at four temporal offsets. The final column visualizes the exact labels at
  the reference frame $t$: orange boxes mark independently moving targets, blue
  boxes mark camera-locked distractors, and the attached line segments and dots
  visualize multi-lag displacement targets for $t{-}1$ through $t{-}4$. Moving
  targets and distractors share the same appearance distribution, requiring
  temporal evidence to distinguish them.}
  \label{fig:generator}
\end{figure*}

Figure~\ref{fig:generator} shows four generated clips with different background families and camera motion, together with the exact labels at the reference frame: independently moving targets, camera-locked distractors, and their multi-lag displacement targets. Targets and distractors share one appearance distribution, so only their motion separates them.

\paragraph{Sampling hierarchy.}
Each training step draws one input resolution (256, 320, 384, or 512 pixels, with equal probability) and one clip length $T\in\{3,5,7\}$ (probabilities 0.2, 0.5, and 0.3), shared by all GPUs so that every batch has a single shape. Each clip then independently draws an object-count bin, an object-size bin, a speed bin, and a motion type, as specified below. Every clip consists of $T$ consecutive frames that start at a uniformly random frame of a 24-frame session; frames are never skipped, so apparent displacement varies through object and camera speed rather than through temporal gaps. Sequences are rendered directly at the selected resolution rather than generated once and rescaled. Unless noted otherwise, lengths are in pixels of the rendered resolution, rates are per frame, and every parameter is drawn uniformly from the stated range.

\paragraph{Object counts.}
The object-count bin is \emph{sparse} (probability 0.2; 1--4 independent targets and 0--2 camera-locked distractors), \emph{normal} (0.6; 5--12 and 3--8), or \emph{dense} (0.2; 13--24 and 6--12). Counts are drawn uniformly within the bin. Among independent targets, 15\% (at least two when a clip has two or more targets) are constructed to enter or exit the field of view during the session.

\paragraph{Background and camera.}
Each session begins with a coherent latent background sampled from five procedural families: multiscale cloud-like clutter, scale-free spectral textures, smooth gradients, structured ridges, and cellular regions. Its mean intensity is 0.36--0.58 and its contrast 0.065--0.145 on a $[0,1]$ scale, and the same latent scene is retained throughout the session. Each frame is produced by warping the background with a camera transformation $\mathcal{C}_t$ whose parameters are drawn once per session:
\begin{itemize}
    \item \emph{translation}: constant velocity of 0.05--3.0\,px/frame in a random direction plus constant acceleration of 0--0.025\,px/frame$^2$ in an independent random direction;
    \item \emph{rotation}: 0.02--1.20$^\circ$/frame with random sign, plus a $0.1^\circ$ sinusoidal wobble;
    \item \emph{zoom}: scale $1+\zeta t$ with $\zeta\in[-0.0015,0.0015]$;
    \item \emph{jitter}: a correlated offset $\mathbf{j}_t=0.78\,\mathbf{j}_{t-1}+\boldsymbol{\epsilon}_t$ with $\boldsymbol{\epsilon}_t\sim\mathcal{N}(\mathbf{0},\sigma_j^2\mathbf{I})$ and $\sigma_j\in[0.04,0.30]$\,px, plus a smooth sway of 0.35\,px amplitude.
\end{itemize}
Gaussian read noise with a per-session standard deviation of 0.012--0.045 is added after the geometric transformation, so the background remains temporally coherent while individual frames retain sensor-level variation.

\paragraph{Motion.}
All independent targets in a clip share one motion type, drawn with probabilities curved 0.30, linear 0.20, elliptical 0.15, circular 0.05, accelerated 0.10, sinusoidal 0.10, and piecewise 0.10. Each target draws its speed log-uniformly within the clip's speed bin and its direction uniformly. Speed bins are defined at 384 pixels and scaled by the resolution divided by 384: quasi-static 0.1--1, slow 1--3, moderate 3--8, and fast 8--17\,px/frame, with probabilities 0.25, 0.35, 0.25, and 0.15. The motion types are:
\begin{itemize}
    \item \emph{linear}: constant velocity;
    \item \emph{curved}: constant turn rate along an arc of radius 45--220\,px;
    \item \emph{circular} and \emph{elliptical}: orbits with major radius from 10\,px to $\min(58,\,0.18H)$\,px for image size $H$, minor radius 0.30--0.78 times the major radius for ellipses, and angular rate equal to speed divided by the major radius;
    \item \emph{sinusoidal}: forward motion plus a perpendicular oscillation with amplitude and angular rate defined as for ellipses;
    \item \emph{accelerated}: constant velocity plus a constant acceleration with each component in $[-0.06,0.06]$\,px/frame$^2$;
    \item \emph{piecewise}: one turn of 30--150$^\circ$ with a speed change by a factor of 0.6--1.4, at a random time within the 24-frame session, so a clip may or may not contain the turn.
\end{itemize}
Camera-locked distractors have no independent motion. Curved and elliptical motion are emphasized to represent realistic nonuniform paths, while linear and circular motion provide complementary limiting cases.

\paragraph{Appearance and observability.}
Each source has a persistent identity and an independently sampled appearance. Its shape is a star, circle, ellipse, rectangle, triangle, or irregular polygon, and its size is drawn log-uniformly within the clip's size bin: 1--3, 4--8, 9--16, or 17--32 pixels, with probabilities 0.30, 0.30, 0.25, and 0.15. Size bins are defined in input pixels and do not scale with resolution. Sources spin at up to 0.025\,rad/frame and are blurred by a Gaussian point-spread function with $\sigma\in[0.2,1.5]$\,px.
Contrast is set by the peak signal-to-clutter ratio (SCR), measured against the local background standard deviation including the noise floor. Each source draws a visibility level: \emph{clear} (probability 0.30; SCR 5--8), \emph{medium} (0.45; SCR 3.5--5), \emph{faint} (0.20; SCR 2--3.5), or \emph{intermittent} (0.05; SCR 2.5--4). Intermittent sources fade sinusoidally with depth 0.15--0.35 and drop out every fourth frame, when their SCR is multiplied by 0.12. Of the other sources, 30\% fade sinusoidally with depth 0.05--0.35, and their peak SCR is kept at or above 2. Independently, 15\% of sources have negative contrast, and 15\% invert polarity for 8--14 frames. A source is labeled observable in a frame when it lies inside the image and its peak SCR is at least 1.75 or its integrated signal-to-noise ratio is at least 3; only observable sources contribute supervision in that frame.
Independently moving targets and camera-locked distractors share all of these appearance distributions, so shape, size, contrast, and intensity do not reveal whether an object moves relative to the scene. The network must use temporal evidence rather than associate a visual template with a motion class. The generator returns exact centers, extents, identities, visibility states, motion classes, and correspondences for every frame.

\section{Formulation and Transfer Protocol}
\label{sec:app_formulation}

This section gives the full formulation summarized in Secs.~\ref{sec:framework_overview} and~\ref{sec:downstream_transfer}.

\paragraph{Pretraining.}
Let an input clip be
\begin{equation}
\mathbf{X}=\{\mathbf{I}_{1},\ldots,\mathbf{I}_{T}\},
\end{equation}
where predictions are defined on reference frame $T$. A multi-frame trunk $f_\theta$, instantiated here as a standard video backbone, maps the clip to
\begin{equation}
\mathbf{Z}=f_\theta(\mathbf{X}).
\end{equation}
The form of $\mathbf{Z}$ depends on the architecture: it may be a multi-scale pyramid, recurrent state, or fused reference-frame representation. MBA does not prescribe the trunk; although we evaluate standard video backbones, other temporal pipelines could be supported through an appropriate adapter.

During pretraining, an architecture-specific adapter $a_\phi$ maps the native representation to a temporary motion head $h_\psi$:
\begin{equation}
\hat{\mathbf{Y}}=h_\psi\!\left(a_\phi(f_\theta(\mathbf{X}))\right).
\end{equation}
The synthetic clip and its annotations are generated jointly:
\begin{equation}
(\mathbf{X},\mathbf{Y})=G(\mathbf{z}),
\end{equation}
where $\mathbf{z}\sim p(\mathbf{z})$ contains the background, camera transformation, independent object motion, object appearance, visibility events, and sensor effects of Sec.~\ref{sec:procedural_motion_world}, and $G$ is a fixed procedural renderer with no learnable parameters. Pretraining optimizes
\begin{equation}
\begin{split}
(\theta^\star,\phi^\star,\psi^\star)
={}&\arg\min_{\theta,\phi,\psi}
\mathbb{E}_{\mathbf{z}\sim p(\mathbf{z})}
\left[
\mathcal{L}_{\mathrm{MBA}}
\left(\hat{\mathbf{Y}},\mathbf{Y}\right)
\right].
\end{split}
\end{equation}
The adapter and temporary head are then discarded, leaving the transferred initialization
\begin{equation}
\theta_{\mathrm{MBA}}=\theta^\star.
\end{equation}
Thus, the learned representation transfers without the synthetic head or any additional inference module.

\paragraph{Pretraining loss.}
This paragraph gives complete definitions of the loss terms summarized in Sec.~\ref{sec:motion_objective}. The temporary head operates on an $H'\times W'$ output grid at stride $s=2$, and its four convolutional branches predict
\begin{enumerate}
    \item a center heatmap $\hat{\mathbf{H}}\in(0,1)^{2\times H'\times W'}$ for reference frame $T$, with one channel per motion class (independent versus camera-locked);
    \item subpixel center offsets $\hat{\mathbf{O}}\in\mathbb{R}^{2\times H'\times W'}$;
    \item object extents $\hat{\mathbf{E}}\in\mathbb{R}_{+}^{2\times H'\times W'}$; and
    \item association displacements $\hat{\mathbf{D}}^{(k)}\in\mathbb{R}^{2\times H'\times W'}$ to each earlier frame $T-k$, $k=1,\ldots,K$, with $K=T-1$.
\end{enumerate}
All targets and losses below are accumulated over the clips of a mini-batch; we omit the clip index for brevity.

\paragraph{Loss targets.}
Let $\mathcal{V}$ be the set of objects visible in reference frame $T$, with $N=|\mathcal{V}|$. Object $j\in\mathcal{V}$ has center $\mathbf{c}_{j,T}$ and extent $(w_j,h_j)$ in input pixels, and motion class $y_j\in\{1,2\}$. It is assigned to the output cell $\tilde{\mathbf{c}}_j=\lfloor\mathbf{c}_{j,T}/s\rfloor$, with offset target $\mathbf{o}_j=\mathbf{c}_{j,T}/s-\tilde{\mathbf{c}}_j$ and extent target $\mathbf{e}_j=(w_j,h_j)/s$ in output-grid units. Each object places a Gaussian at its cell,
\begin{equation}
g_j(\mathbf{u})=
\exp\!\left(-\frac{\lVert\mathbf{u}-\tilde{\mathbf{c}}_j\rVert^2}{2\sigma_j^2}\right),
\end{equation}
where $\mathbf{u}$ indexes output cells. The Gaussian is truncated to the window $\lVert\mathbf{u}-\tilde{\mathbf{c}}_j\rVert_\infty\le r_j$, with radius $r_j=\lfloor\min(w_j,h_j)/(2s)\rfloor$ and $\sigma_j=\max(r_j/3,\,1/2)$; an object with $r_j=0$ marks only its own cell. The target heatmap keeps, in each motion-class channel, the strongest response among objects of that class:
\begin{equation}
H_{c\mathbf{u}}=\max_{j\in\mathcal{V}:\,y_j=c}\,g_j(\mathbf{u}),\qquad c\in\{1,2\},
\end{equation}
which is zero where no object of class $c$ is present. For association, the lag-$k$ target is
\begin{equation}
\mathbf{d}_{j}^{(k)}=
\frac{\mathbf{c}_{j,T-k}-\mathbf{c}_{j,T}}{s},
\end{equation}
defined on the set $\mathcal{P}$ of valid pairs $(j,k)$ with $j\in\mathcal{V}$, $1\le k\le K$, and object $j$ visible in frame $T-k$. Association is thus supervised only when the same object is observable at both temporal positions.

\paragraph{Loss terms.}
The center term is the penalty-reduced focal loss of CenterNet,
\begin{equation}
\mathcal{L}_{\mathrm{focal}}=-\frac{1}{N_{+}}\sum_{c=1}^{2}\sum_{\mathbf{u}}\ell\big(\hat{H}_{c\mathbf{u}},H_{c\mathbf{u}}\big),
\end{equation}
\begin{equation}
\ell(\hat{h},h)=
\begin{cases}
(1-\hat{h})^{\alpha}\log\hat{h}, & h=1,\\
(1-h)^{\beta}\,\hat{h}^{\alpha}\log(1-\hat{h}), & h<1,
\end{cases}
\end{equation}
with $\alpha=2$, $\beta=4$, and $N_{+}$ the number of locations where $H_{c\mathbf{u}}=1$ (at least one). Because each object is a positive only in the channel of its own motion class, this term supervises localization and motion classification jointly.

For the regression terms we use the smooth-$\ell_1$ penalty instead of CenterNet's $\ell_1$, averaged over the two coordinates,
\begin{equation}
\rho(\mathbf{r})=\frac{1}{2}\sum_{q=1}^{2}\varphi(r_q),
\end{equation}
where $\varphi(r)=\frac{1}{2}r^2$ if $|r|<1$ and $\varphi(r)=|r|-\frac{1}{2}$ otherwise. Predictions are read at each object's cell $\tilde{\mathbf{c}}_j$:
\begin{align}
\mathcal{L}_{\mathrm{offset}}&=\frac{1}{N}\sum_{j\in\mathcal{V}}\rho\big(\hat{\mathbf{O}}(\tilde{\mathbf{c}}_j)-\mathbf{o}_j\big),\\
\mathcal{L}_{\mathrm{size}}&=\frac{1}{N}\sum_{j\in\mathcal{V}}\rho\big(\hat{\mathbf{E}}(\tilde{\mathbf{c}}_j)-\mathbf{e}_j\big),\\
\mathcal{L}_{\mathrm{assoc}}&=\frac{1}{|\mathcal{P}|}\sum_{(j,k)\in\mathcal{P}}\rho\big(\hat{\mathbf{D}}^{(k)}(\tilde{\mathbf{c}}_j)-\mathbf{d}_j^{(k)}\big).
\end{align}
The association term averages over all valid object--lag pairs jointly, and a regression term with no valid target is set to zero.

The pretraining objective is
\begin{equation}
\begin{split}
\mathcal{L}_{\mathrm{MBA}}={}&
\mathcal{L}_{\mathrm{focal}}
+\lambda_{\mathrm{off}}\mathcal{L}_{\mathrm{offset}}\\
&+\lambda_{\mathrm{size}}\mathcal{L}_{\mathrm{size}}
+\lambda_{\mathrm{assoc}}\mathcal{L}_{\mathrm{assoc}},
\end{split}
\end{equation}
with $\lambda_{\mathrm{off}}=0.5$, $\lambda_{\mathrm{size}}=0.1$, and $\lambda_{\mathrm{assoc}}=0.5$.

\paragraph{Transfer.}
After pretraining, $\theta_{\mathrm{MBA}}$ initializes the same backbone in a downstream model. Any bridge to the original decoder or neck is initialized with the task-specific head:
\begin{equation}
\hat{\mathbf{Y}}_{\mathrm{real}}=
q_\omega\!\left(
b_\eta\!\left(
f_{\theta_{\mathrm{MBA}}}(\mathbf{X}_{\mathrm{real}})
\right)
\right),
\end{equation}
where $b_\eta$ is an optional bridge and $q_\omega$ is the original segmentation, detection, or tracking head.

Unless stated otherwise, the full backbone remains trainable. MBA is an initialization, not a frozen feature extractor, and adapts with the downstream model to real appearance, sensor characteristics, and task semantics. In each controlled transfer comparison, we fix the downstream architecture, data split, augmentation, optimization schedule, evaluation, and random seed. Only backbone initialization changes: random weights, supervised or self-supervised video pretraining, or $\theta_{\mathrm{MBA}}$. MBA may begin from random weights or continue an existing initialization, enabling direct comparison with that starting point. This protocol isolates the initialization change: MBA adds no inference module, downstream parameter, or real annotation.

\section{Implementation Details}
\label{sec:app_impl}

\paragraph{MBA pretraining.}
We pretrain MViTv2-S and Slow-R50 from random weights or Kinetics-400 supervised weights~\cite{kay2017kinetics}. Each run uses 60k AdamW steps with data-parallel training on eight NVIDIA L40 GPUs (two nodes), backbone and temporary-head learning rates of $3\times10^{-4}$ and $10^{-3}$, weight decay 0.05, a linear warm-up over 3k steps followed by cosine decay to 1\% of the peak rates, gradient clipping at norm 10, and an exponential moving average (EMA) with decay 0.9999. Clips are rendered at 256, 320, 384, or 512 pixels with equal probability; the batch size depends on resolution, with 8, 5, 3, or 2 clips per GPU (64, 40, 24, or 16 clips per step). Generator distributions are listed in Appendix~\ref{sec:app_generator}. Clip lengths vary within a run: the backbone processes all $T$ frames at temporal stride one, and the temporary head always predicts displacement maps for lags $k=1,\dots,6$. For a $T$-frame clip, only lags $k\le T-1$ are supervised, each only for objects observable in both the reference frame and frame $T-k$; the remaining displacement channels receive no gradient. Every 2.5k steps, the EMA model is evaluated on held-out synthetic validation clips. We transfer the EMA backbone of the checkpoint with the highest synthetic detection F1 (step 55k--60k, depending on the run) and discard the temporary head; no real data is used in this choice.

\paragraph{MIST transfer.}
Both backbones use the same recipe. Inputs are 5-frame clips at $384\times384$ with random flips, crops, and rotations, and the loss combines MISTNet's soft-IoU, binary cross-entropy, and sufficiency terms~\cite{gao2026mist} with weights 1, 0.2, and 0.01. We train for 48 epochs with AdamW ($\beta=(0.9,0.999)$), learning rates of $5\times10^{-5}$ for the backbone, $10^{-4}$ for its temporal position embeddings, and $3\times10^{-4}$ for the bridge and decoder, weight decay $10^{-4}$ (none on biases and normalization parameters), a one-epoch warm-up followed by cosine decay to 1/300 of the peak rate, gradient clipping at norm 1, and bf16 precision. Each update uses 2 clips on each of four L40 GPUs with two accumulation steps (16 clips). Model evaluation and checkpoint selection follow MISTNet's official protocol~\cite{gao2026mist}, identically for every initialization.

\paragraph{ITSDT-15K transfer.}
MViTv2-S newest-frame P2--P5 features feed a YOLOX-nano PAFPN and head with strides 4--32 (IoU, objectness, and classification losses; SimOTA assignment). Each $640\times480$ frame is scaled by 0.8 and padded to a $512\times512$ canvas, and clips have 5 frames. Augmentation is applied identically to all frames of a clip: Mosaic, random resizing (0.5--2), $512\times512$ cropping, horizontal flipping, and MixUp ($p{=}0.5$). We use AdamW with learning rate $4\times10^{-3}$ ($0.1\times$ for the backbone), weight decay 0.05 (none on biases and normalization parameters), a 1k-iteration linear warm-up, an EMA of the weights, bf16 precision, and a global batch of 32 clips (4 per GPU on eight L40 GPUs). Models are trained for the first 50 epochs of a 100-epoch schedule whose learning rate is constant until its midpoint, so training proceeds at a constant rate after warm-up. The EMA is evaluated on sequences 41--57 during training, and we report the test results of the evaluated epoch with the highest validation F1. Testing uses the Tridos evaluator with confidence 0.001 and NMS IoU 0.65.

\paragraph{DUST transfer.}
MViTv2-S P2--P5 features feed OrbitTrack's YOLOX PAFPN and detection head, initialized randomly. Inputs are 3-frame clips at $512\times512$ (Appendix~\ref{sec:app_dust}). We train for 300 epochs with AdamW, learning rate $4\times10^{-3}$ ($0.1\times$ for the backbone), weight decay 0.05 (none on biases and normalization parameters), a 1k-iteration linear warm-up, a constant rate until epoch 150 and cosine decay to $2\times10^{-4}$ at epoch 300, an EMA of the weights, bf16 precision, and a global batch of 32 clips (4 per GPU on eight L40 GPUs). Augmentation follows YOLOX (Mosaic, MixUp, random resizing, HSV jitter, and horizontal flipping), with Mosaic and MixUp disabled for the final 20 epochs. Detection uses NMS with IoU 0.2; checkpoint and threshold selection are described in Appendix~\ref{sec:app_dust}.

\paragraph{Metrics.}
For MIST, we report mean intersection over union (mIoU), normalized IoU (nIoU), probability of detection $P_d$, and false-alarm rate $F_a$. Higher mIoU, nIoU, and $P_d$ indicate better performance, whereas lower $F_a$ is preferred. We report $F_a$ in units of $10^{-6}$. For DUST, detection performance is evaluated using average precision (AP) and optimized detection F1. Tracking performance is measured using precision, recall, tracking F1, MOTA, and IDF1. Detection and tracking checkpoints are selected independently because their optimal epochs do not necessarily coincide.

\section{Motion-Probe Protocol}
\label{sec:app_probe}

This section details the frozen-backbone motion probes of Sec.~\ref{sec:motion_probe} and reports results for every test condition.

\begin{table*}[t]
  \centering
  \small
  \setlength{\tabcolsep}{12pt}
  \renewcommand{\arraystretch}{1.15}
  \begin{tabular}{@{}lrrll@{}}
    \toprule
    Split & Clips & Eligible obj. & Shapes / background & Size (px) \\
    \midrule
    Probe training   & 2{,}000 & 26{,}871 & training / training & 1--32 \\
    Probe validation &     400 &  4{,}943 & training / training & 1--32 \\
    In-distribution test &  600 &  7{,}624 & training / training & 1--32 \\
    Seen             &     600 &  7{,}606 & training / training & 12--32 \\
    Letters          &     600 &  7{,}603 & glyphs / training   & 12--32 \\
    New background   &     600 &  7{,}608 & training / new      & 12--32 \\
    Unseen           &     600 &  7{,}602 & glyphs / new        & 12--32 \\
    \bottomrule
  \end{tabular}
  \caption{\textbf{Motion-probe benchmark.} The last four splits share seeds and differ only in appearance; they are scored on the 7{,}586 objects eligible in all four.}
  \label{tab:app_probe_sets}
\end{table*}

\begin{table*}[t]
  \centering
  \small
  \setlength{\tabcolsep}{4pt}
  \renewcommand{\arraystretch}{1.15}
  \begin{tabular}{@{}ll cccccc ccccc@{}}
    \toprule
    & & \multicolumn{6}{c}{Motion AUC\,$\uparrow$} & \multicolumn{5}{c}{Velocity $R^2$\,$\uparrow$} \\
    \cmidrule(lr){3-8}\cmidrule(lr){9-13}
    Backbone & Initialization & In-dist. & Seen & Letters & New bg & Unseen & Shuffled & In-dist. & Seen & Letters & New bg & Unseen \\
    \midrule
    MViTv2-S & K400 supervised       & 0.74 & 0.78 & 0.76 & 0.78 & 0.76 & 0.73 & 0.22 & 0.32 & 0.05 & 0.19 & $-$0.01 \\
             & MaskFeat (K400 SSL)   & 0.74 & 0.80 & 0.79 & 0.81 & 0.81 & 0.80 & 0.45 & 0.62 & 0.58 & 0.61 & 0.58 \\
             & MBA (from K400)       & 0.99 & 1.00 & 0.99 & 0.99 & 0.96 & 0.84 & 0.96 & 0.97 & 0.88 & 0.91 & 0.85 \\
             & MBA (from scratch)    & 0.99 & 1.00 & 0.99 & 0.99 & 0.97 & 0.82 & 0.95 & 0.97 & 0.91 & 0.93 & 0.88 \\
    \midrule
    Slow-R50 & K400 supervised       & 0.67 & 0.67 & 0.65 & 0.65 & 0.64 & 0.65 & 0.09 & 0.15 & $-$0.11 & 0.04 & $-$0.16 \\
             & $\rho$BYOL (K400 SSL) & 0.69 & 0.69 & 0.61 & 0.65 & 0.58 & 0.61 & 0.08 & 0.15 & $-$0.29 & 0.06 & $-$0.61 \\
             & MBA (from K400)       & 0.98 & 0.99 & 0.95 & 0.90 & 0.83 & 0.69 & 0.96 & 0.97 & 0.85 & 0.89 & 0.84 \\
             & MBA (from scratch)    & 0.97 & 0.98 & 0.94 & 0.94 & 0.89 & 0.71 & 0.96 & 0.97 & 0.91 & 0.91 & 0.88 \\
    \bottomrule
  \end{tabular}
  \caption{\textbf{Motion probes across all test conditions.} \emph{In-dist.} uses training appearances with 1--32 pixel objects; the remaining columns use the paired 12--32 pixel splits. \emph{Shuffled} applies the motion probe to unseen clips whose four earlier frames are permuted. All probes are trained once on the probe-training split and applied unchanged.}
  \label{tab:app_probe_full}
\end{table*}

\begin{table*}[t]
  \centering
  \small
  \setlength{\tabcolsep}{8pt}
  \renewcommand{\arraystretch}{1.15}
  \begin{tabular}{@{}l ccc ccc c@{}}
    \toprule
    & \multicolumn{3}{c}{Motion AUC} & \multicolumn{3}{c}{Velocity $R^2$\,$\uparrow$} & Objectness \\
    \cmidrule(lr){2-4}\cmidrule(lr){5-7}
    Variant & normal\,$\uparrow$ & shuffled & static & lag 1 & 5-frame & own & AUC \\
    \midrule
    Full MBA (15k steps)             & 0.98 & 0.83 & 0.57 & 0.90 & 0.92 & 0.85 & 0.99 \\
    single lag ($K{=}1$)             & 0.98 & 0.83 & 0.57 & 0.91 & 0.88 & 0.85 & 0.99 \\
    no association                   & 0.97 & 0.83 & 0.56 & 0.74 & 0.72 & 0.68 & 0.98 \\
    separate looks                   & 0.78 & 0.68 & 0.54 & 0.88 & 0.89 & 0.79 & 0.99 \\
    no distractors                   & 0.75 & 0.70 & 0.53 & 0.88 & 0.90 & 0.75 & 0.98 \\
    no ego-motion                    & 0.75 & 0.70 & 0.55 & 0.84 & 0.85 & 0.70 & 0.99 \\
    static frames                    & 0.61 & 0.62 & 0.53 & 0.01 & 0.04 & $-$0.02 & 0.97 \\
    \bottomrule
  \end{tabular}
  \caption{\textbf{Absolute ablation probe results} on the unseen split (letters on unseen backgrounds). \emph{Shuffled} and \emph{static} apply the motion probe to clips with permuted earlier frames or a repeated newest frame. One pretraining run per variant.}
  \label{tab:app_ablation}
\end{table*}

\paragraph{Benchmark rendering.}
The probe benchmark is rendered with the unchanged MBA generator. Per-clip settings (object-size bin, speed bin, trajectory type, and object counts) are sampled exactly as in pretraining, at a fixed resolution of $384\times384$ pixels. Each clip is a random 5-frame window of a 24-frame session. The benchmark is generated once from fixed seeds, disjoint from the seeds used in pretraining, and is identical for every backbone. Table~\ref{tab:app_probe_sets} lists the splits. An object is \emph{eligible} if, at the newest frame, it is visible, observable, and its center lies inside the image; only eligible objects are scored. About 61\% of eligible objects are independent movers and the rest are camera-locked distractors.

\paragraph{Paired appearance variants.}
The seen, letters, new-background, and unseen splits use the same seeds. Replacement shapes and backgrounds are drawn from separate random streams after all original random draws have been consumed. Each variant therefore has the same camera path, object positions, trajectories, sizes, signal-to-clutter ratios, contrast polarities, dropouts, and sensor noise; only the object shapes and/or background pixels differ. \emph{Glyphs} are 32 letters and digits (A--Z and 2--9, excluding O, 0, I, and 1, which resemble training shapes). They are rendered with a Hershey font whose cap height equals the object size, rotated by the object orientation, and blurred with the object's point-spread function. Glyphs become illegible below roughly 12 pixels, so the four paired splits use 12--32 pixel objects. The \emph{new backgrounds} come from two families never used in pretraining. Rectangle mosaics contain 25--70 layered, sharp-edged rectangles of random size, orientation, and intensity; no pretraining family has hard straight edges. Star fields add 150--600 static point sources of either polarity to a smooth base; these point sources move only with the camera and act as target-like clutter. Both families are rescaled to the mean intensity and contrast of the background they replace.

\paragraph{Feature readout.}
Every backbone is frozen at the exact weights used to initialize downstream fine-tuning and receives grayscale clips with its own input normalization. We take the newest temporal slice of the four stage outputs P2--P5 (strides 4, 8, 16, and 32), the same maps read by the downstream heads. Each map is sampled bilinearly at the sub-pixel ground-truth object center, and the four samples are concatenated into one feature vector per object. Features are standardized per dimension with the mean and standard deviation of the probe-training split.

\paragraph{Probes and model selection.}
Each probe is trained once per backbone on the probe-training split and then applied unchanged to every test split and input mode.
\begin{itemize}
  \item \emph{Motion class}: logistic regression for independent versus camera-locked objects, with class-balanced binary cross-entropy, optimized with L-BFGS. The L2 weight is selected from $\{10^{-4},10^{-3},10^{-2},10^{-1}\}$ by validation AUC.
  \item \emph{Velocity}: ridge regression of the object's 2D image displacement between the last two frames, in pixels per frame at $384\times384$, over all eligible objects. For camera-locked objects this displacement equals the camera motion. The ridge penalty is $r$ times the mean eigenvalue of $X^\top X$, with $r\in\{10^{-4},\dots,10^{2}\}$ selected by validation $R^2$.
  \item \emph{Objectness}: logistic regression for object centers versus background points, trained and selected like the motion-class probe. Each clip contributes 12 background points, sampled uniformly at least 8 pixels from the image border and outside a radius of 8 pixels plus half the bounding-box diagonal of every object. Background points are seed-keyed and therefore identical across the paired variants.
\end{itemize}
AUC is computed from ranks. Velocity $R^2$ is pooled over both components, $R^2 = 1-\sum_i\|\hat{\mathbf{v}}_i-\mathbf{v}_i\|^2/\sum_i\|\mathbf{v}_i-\bar{\mathbf{v}}\|^2$, so a negative value indicates predictions worse than the mean velocity.

\paragraph{Input controls.}
The \emph{static} control repeats the newest frame five times, removing all motion while preserving the newest-frame appearance. The \emph{shuffled} control permutes the four earlier frames with a seeded, non-identity permutation per clip while keeping the newest frame last. Each frame's content is unchanged, but object trajectories become incoherent. Both controls use the probes trained on unmodified clips. Under shuffling, the lag-1 velocity target no longer matches the displacement present in the input, so we report only motion AUC for this control.

\paragraph{Visual summary.}
Figure~\ref{fig:motion_probe} summarizes the main probe results of Sec.~\ref{sec:motion_probe}. Panel~(a) shows that the paired renderings keep camera paths and trajectories fixed while shapes and backgrounds change. Panel~(b) follows the MViTv2-S velocity probe across these shifts: both MBA initializations stay at $R^2{=}0.85$--$0.93$, whereas supervised K400 falls from 0.32 on seen appearance to 0.05 with letters and 0.19 with new backgrounds, and every model drops below zero on static input. Panel~(c) compares all initializations on the combined unseen split: objectness is decodable from every pretrained backbone (AUC 0.95--0.99), but velocity is decoded well only by MBA ($R^2$ 0.84--0.88 versus $-0.61$ to 0.58). Objectness remains readily decodable across initializations, while velocity decoding is substantially stronger after MBA.

\paragraph{Per-condition results.}
Table~\ref{tab:app_probe_full} separates the two appearance shifts and adds the in-distribution split, which contains objects down to 1 pixel. MBA initializations reach motion AUC of at least 0.97 and velocity $R^2$ of at least 0.95 on this tiny-object split, so the 12--32 pixel restriction of the paired splits does not hide a failure on the smallest objects. For both backbones, letters reduce the velocity $R^2$ of the Kinetics-400 initializations more than new backgrounds do.

\paragraph{Ablation variants.}
The variants of Sec.~\ref{sec:ablation} use the MViTv2-S architecture with a single-channel stem, pretrained from random weights with seed 2027 on the same synthetic stream. Each run follows the 60k-step learning-rate schedule but stops at step 15k; the EMA weights at that step are probed. Each variant changes one setting relative to the reference:
\begin{itemize}
  \item \emph{single lag}: association is supervised for lag 1 only ($K{=}1$) instead of the full track history;
  \item \emph{no association}: the association loss weight is zero, leaving center, motion-class, offset, and size targets;
  \item \emph{separate looks}: independent movers use star, triangle, and irregular shapes with positive contrast, and camera-locked distractors use circle, ellipse, and rectangle shapes with negative contrast, so appearance reveals the motion class;
  \item \emph{no distractors}: the number of camera-locked objects is zero;
  \item \emph{no ego-motion}: the camera is static (no translation, rotation, zoom, or jitter);
  \item \emph{static frames}: every input frame repeats the newest frame, all objects form one class, and the association loss is removed, so pretraining reduces to single-frame detection.
\end{itemize}
Table~\ref{tab:app_ablation} gives the absolute probe results, including the shuffled and static input controls and objectness. Under shuffling, the full model and both objective variants keep motion AUC at 0.83, whereas the three generator variants fall to 0.68--0.70. With static input, every variant is near chance (0.53--0.57), so all of them rely on temporal evidence rather than single-frame cues.

\paragraph{Velocity probe on MIST.}
The MIST probe uses the same frozen backbones and feature readout as the synthetic probes. Clips are causal 5-frame windows at the native $384\times384$ MIST resolution, the resolution used for MIST transfer. Training windows start at every second frame of the official training sequences, and test windows start at every frame of all validation sequences; MIST-Hard results use the validation sequences of the official hard split. Targets come from the annotated bounding boxes: each box has a per-sequence track identity, and the velocity target is the displacement of the box center between the last two frames, in pixels per frame. A link longer than 30 pixels is treated as an identity switch and excluded. The ridge penalty is selected on 11 held-out training sequences, after which the probe is refit on all training sequences and applied once to the validation set. Feature dimensions that are nearly constant on the training data (standard deviation below $10^{-3}$ times the median) are dropped, and standardized test features are clamped to the per-dimension training range; this removes inactive ReLU channels of Slow-R50 and leaves every MViTv2-S dimension unchanged. The probe is trained on 12{,}225 objects and tested on 16{,}429 objects (3{,}406 in MIST-Hard). Velocity $R^2$ is computed as above, and the static control repeats the newest frame. MIST provides no labels that distinguish independently moving targets from scene-fixed structures, so only velocity is probed on MIST.

\paragraph{Scope.}
The benchmark is a single deterministic draw, and each initialization corresponds to one pretraining run; we therefore do not report variance across pretraining seeds. Because the synthetic probe data come from MBA's generator family, those probes measure whether MBA solves its objective through motion under a controlled appearance shift. MIST targets are rendered by an independent synthesis engine and blended into real infrared backgrounds~\cite{gao2026mist}, so the MIST probe extends the velocity measurement beyond MBA's generator family and onto real backgrounds, but not to captured target motion or to motion classification.

\section{DUST Protocol}
\label{sec:app_dust}

\paragraph{Why DUST tests MBA.}
Both RSOs and stars appear as small, point-like responses, often spanning only a few pixels in size. Individual frames may also contain noise, optical artifacts, and background responses that resemble real targets, which are the RSOs. The principal distinction between an RSO and a visually similar star or noise response is its motion across consecutive frames. DUST is therefore closely aligned with MBA: a backbone must recognize consistent motion before it can exploit the appearance of real targets. For DUST's limited-label setting, MBA moves dense motion supervision from manually annotated real sequences to an online synthetic stream whose centers, identities, motion classes, and associations are known by construction. The available DUST labels are then used to adapt these motion-aware features to real sensor appearance and OrbitTrack's task outputs; all initialization variants see the same labeled DUST data.

\paragraph{Data.}
We use the public DUST release~\cite{suthakar2026onorbit} without modification: 1,378 near-infrared frames ($256\times256$ pixels, 1\,Hz) from the Fast Auroral Imager on CASSIOPE, with 4,237 manually verified RSO instances in MOT format.

\paragraph{Split.}
We follow the split of OrbitTrack~\cite{jeong2025orbittrack}. The training set contains 10 sequences of 50 frames each (500 frames; 2023/02/21, 03/16, 03/26, 04/22, 05/08, 05/10, 06/05, 06/19, 07/20, 07/21). The test set contains 12 sequences (878 frames; 2023/01/16, 01/21, 01/25, 03/31, 05/31, 06/03, 06/20, 07/19, 08/04a, 08/04b, 08/05a, 08/05b).

\paragraph{Model selection.}
DUST provides no separate validation split. For every initialization, we therefore select the checkpoint among the last three (epochs 280, 290, and 300) and the confidence threshold that maximize F1 on the training sequences, separately for detection and tracking; the test sequences are used only for reporting. AP does not depend on the confidence threshold and is reported for the selected detection checkpoint. The Slow-R50 DUST models are trained on 8 of the 10 training sequences, with two sequences (2023/02/21 and 2023/06/05) initially held out, and are selected on all 10 with the same procedure. OrbitTrack$^\dagger$ follows the original OrbitTrack protocol, in which checkpoints and thresholds are selected on the test sequences; this can only favor the baseline.

\paragraph{Annotations.}
The published OrbitTrack result uses the same frames with 4,237 manually verified RSO instances, which are the same as the public release. All our models and OrbitTrack$^\dagger$ are trained and evaluated on the public annotations; the published row of Table~\ref{tab:dust_results} is shown for reference only.

\paragraph{Input.}
Frames are resized to $512\times512$ for the MViTv2-S variants and to $768\times768$ for OrbitTrack$^\dagger$, as in~\cite{jeong2025orbittrack}. Each clip contains $T{=}3$ consecutive frames, and the newest frame is the reference.

\section{Additional Results and Discussion}
\label{sec:app_qualitative}

\begin{figure}[t]
  \centering
  \includegraphics[width=\columnwidth]{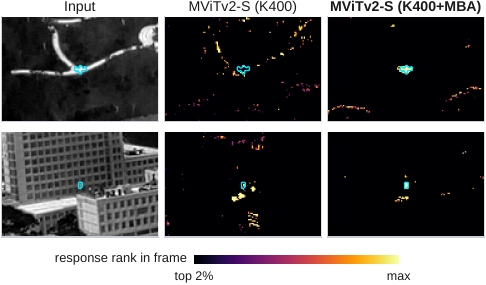}
  \caption{\textbf{Framewise response concentration on MIST-Hard.}
  Two challenging examples compare MViTv2-S initialized from Kinetics-400 (K400)
  with the same backbone after MBA pretraining (K400+MBA); the decoder, head and
  training recipe are identical. Each map shows only the top 2\% of the model's
  responses within the frame, from lower-ranked (purple) to the maximum (yellow);
  the cyan outline marks the ground-truth target. The K400-initialized model misses
  both targets and responds to road edges and building structure, whereas the
  MBA-pretrained model places its strongest responses on the target.}
  \label{fig:response_maps}
\end{figure}

\paragraph{Initialization comparison.}
Self-supervised K400 pretraining is not consistently better than supervised K400 on MIST (Table~\ref{tab:init_ablation}): MaskFeat trails supervised K400 on both MIST splits for MViTv2-S (71.54 vs.\ 72.44 and 63.88 vs.\ 65.26), and $\rho$BYOL is below supervised K400 on MIST-All for Slow-R50 (65.28 vs.\ 66.75). The advantage of MBA therefore does not come from self-supervision alone. The 15k-step ablation model already matches the 60k-step probes (Sec.~\ref{sec:ablation}), although data volume is not fully isolated.

\paragraph{DUST.}
RSOs are weak point-like signals that can resemble stars, noise, and optical artifacts in a single frame, so temporal evidence is important for detection. DUST therefore directly tests the MBA hypothesis, and the gains in Table~\ref{tab:dust_results} are consistent with temporal features remaining useful after transfer to real on-orbit imagery. Because the OrbitTrack head is fixed, these differences reflect backbone initialization within the controlled MViTv2-S comparison, not a new downstream detector. Identity-oriented metrics improve less than detection: MBA appears to strengthen target discovery and temporal continuity more than identity association, which remains tied to the downstream tracker.

\paragraph{Qualitative results.}
Figure~\ref{fig:qualitative} shows representative MIST-Hard and DUST scenes in which K400+MBA reduces missed targets and false alarms relative to the published baselines and to the same MViTv2-S architecture with K400 initialization.

\paragraph{Ablation targets.}
Besides lag-1 velocity, the ablation probes regress 5-frame displacement, which tests longer-horizon motion, and camera-compensated (\emph{own}) displacement, which tests whether the backbone separates object motion from ego-motion.

\paragraph{Response maps.}
Figure~\ref{fig:response_maps} shows framewise response maps for two MIST-Hard clips, using the same MViTv2-S architecture, decoder, head, and training recipe with K400 or K400+MBA initialization. Only the top 2\% of responses in each frame are shown. The K400-initialized model misses both targets and responds to road edges and building structure, whereas the MBA-pretrained model places its strongest responses on the targets. This is consistent with the higher probability of detection on MIST-Hard (93.59 to 96.85, Table~\ref{tab:mist_results}).

\section{Societal Impact}
\label{sec:app_impact}
MBA aims to make dim, few-pixel moving objects easier to detect and track. Beneficial applications include space situational awareness and collision avoidance for resident space objects, airspace safety, search and rescue, and wildlife monitoring. The same capability could also strengthen surveillance or military target detection and tracking in infrared and long-range imagery. Our pretraining data are fully synthetic and contain no personal data, and all downstream evaluation uses existing public benchmarks. MBA does not recognize or identify individuals, but any deployment involving people should follow applicable law and independent oversight. Our results come from single runs on three benchmarks, so missed detections and false alarms remain possible under new sensors and scenes; safety-critical systems should be validated on their own target domain before use.

\space

\end{document}